\def\COMBINEDSUPP{}

\documentclass[10pt,twocolumn,letterpaper]{article}

\usepackage[pagenumbers]{cvpr}

\ifdefined\XeTeXrevision
  \usepackage{fontspec}
\else
  \usepackage[T1]{fontenc}
\fi

\newcommand{\red}[1]{{\color{red}#1}}
\newcommand{\todo}[1]{{\color{red}#1}}
\newcommand{\TODO}[1]{\textbf{\color{red}[TODO: #1]}}

\usepackage{enumitem}
\newsavebox{\fitwidthbox}
\newcommand{\fitwidth}[1]{\sbox{\fitwidthbox}{#1}%
  \ifdim\wd\fitwidthbox>\linewidth\resizebox{\linewidth}{!}{\usebox{\fitwidthbox}}\else\usebox{\fitwidthbox}\fi}
\usepackage{varwidth}
\newcommand{\fitwidthv}[1]{\sbox{\fitwidthbox}{\begin{varwidth}{\maxdimen}\centering #1\end{varwidth}}%
  \ifdim\wd\fitwidthbox>\linewidth\resizebox{\linewidth}{!}{\usebox{\fitwidthbox}}\else\usebox{\fitwidthbox}\fi}

\definecolor{cvprblue}{rgb}{0.21,0.49,0.74}
\usepackage{xr-hyper}
\usepackage[pagebackref,breaklinks,colorlinks,allcolors=cvprblue]{hyperref}
\ifdefined\COMBINEDSUPP\else
\fi
\newcommand{\suppref}[1]{\ifdefined\COMBINEDSUPP\ref{#1}\else\ref{supp-#1}\fi}

\def\paperID{} 
\def\confName{CVPR}
\def\confYear{2027}

\title{Mafia-MD: Forecasting Human Decisions from Multimodal Group Discussion}

\author{%
\href{https://orcid.org/0009-0007-1647-8868}{Daniil Storonkin}$^{1,2}$\quad
Viacheslav Naumov$^{3}$\quad
\href{https://orcid.org/0000-0002-5257-3789}{Vasily Klucharev}$^{3}$\\[3pt]
\href{https://orcid.org/0000-0002-3308-8825}{Ilya Makarov}$^{2,1}$\quad
\href{https://orcid.org/0000-0001-6196-0564}{Andrey Savchenko}$^{3,4}$\\[6pt]
{\normalsize $^{1}$ITMO University, Saint Petersburg, Russia}\\
{\normalsize $^{2}$AXXX, Moscow, Russia}\\
{\normalsize $^{3}$HSE University, Moscow, Russia\quad $^{4}$Sber AI Lab}\\[3pt]
{\small\texttt{dastoronkin@itmo.ru}\quad}%
}

\hypersetup{pdftitle={Mafia-MD: Forecasting Human Decisions from Multimodal Group Discussion},
  pdfauthor={Daniil Storonkin, Viacheslav Naumov, Vasily Klucharev, Ilya Makarov, Andrey Savchenko}}

\begin{document}
\maketitle
\begin{abstract}
Mafia-MD links multimodal group discussion to subsequent actions recorded by an online Mafia platform. The corpus contains 2,937 naturally occurring Russian-language games, 93,882 audiovisual speech clips and approximately 1,438 hours of eligible speech-clip coverage. Its benchmark predicts whether a participant's first vote differs from their earlier nomination, using only observations before voting. This provides an action-based target for learning participant-aligned representations and testing what they add beyond public events and language. Target-transcript models improve a strong TabM baseline by 2.77 and 2.53 AUROC points on two same-platform, game-disjoint cohorts. Adding other-player transcripts and expanded public history through a separate branch gives a further 1.50 and 1.83 points; matched input controls show a positive speech increment on replication, while the historical estimate remains uncertain. A frozen-model audit retains a 3.53-point transcript gain on 50 exploratory account-disjoint games. The visual study tests behavioral responsiveness, capture conditions, within-person changes, temporal processing and adaptation. Visual features respond to speaking and laughter and capture recording conditions, yet their tested additions to state or transcript models give no consistent forecasting gain. The public data release contains embeddings and clip metadata. Baseline code and result summaries accompany the release.
The data release is hosted at \url{https://huggingface.co/datasets/SODA2207/MafiaMD}.
\end{abstract}

\section{Introduction}
\label{sec:intro}

Multimodal group-interaction benchmarks have studied speaker grounding, conversational references, and social-state understanding \cite{lee2024modeling,li2026onlinemmsi,li2026omnimmsi,wang2026meetingtom, Nguyen_2026_CVPR}. Here we ask whether observations of a discussion help predict a participant's subsequent choice. This requires a defined observation cutoff and an outcome recorded independently of the media. Public-state baselines are also necessary: nominations and earlier actions may already predict much of the outcome, even without speech or video. The contribution of each modality should therefore be measured against the information already available.

\begin{figure*}[t]
\centering
\includegraphics[width=0.98\textwidth,trim={0 0 0 0},clip]{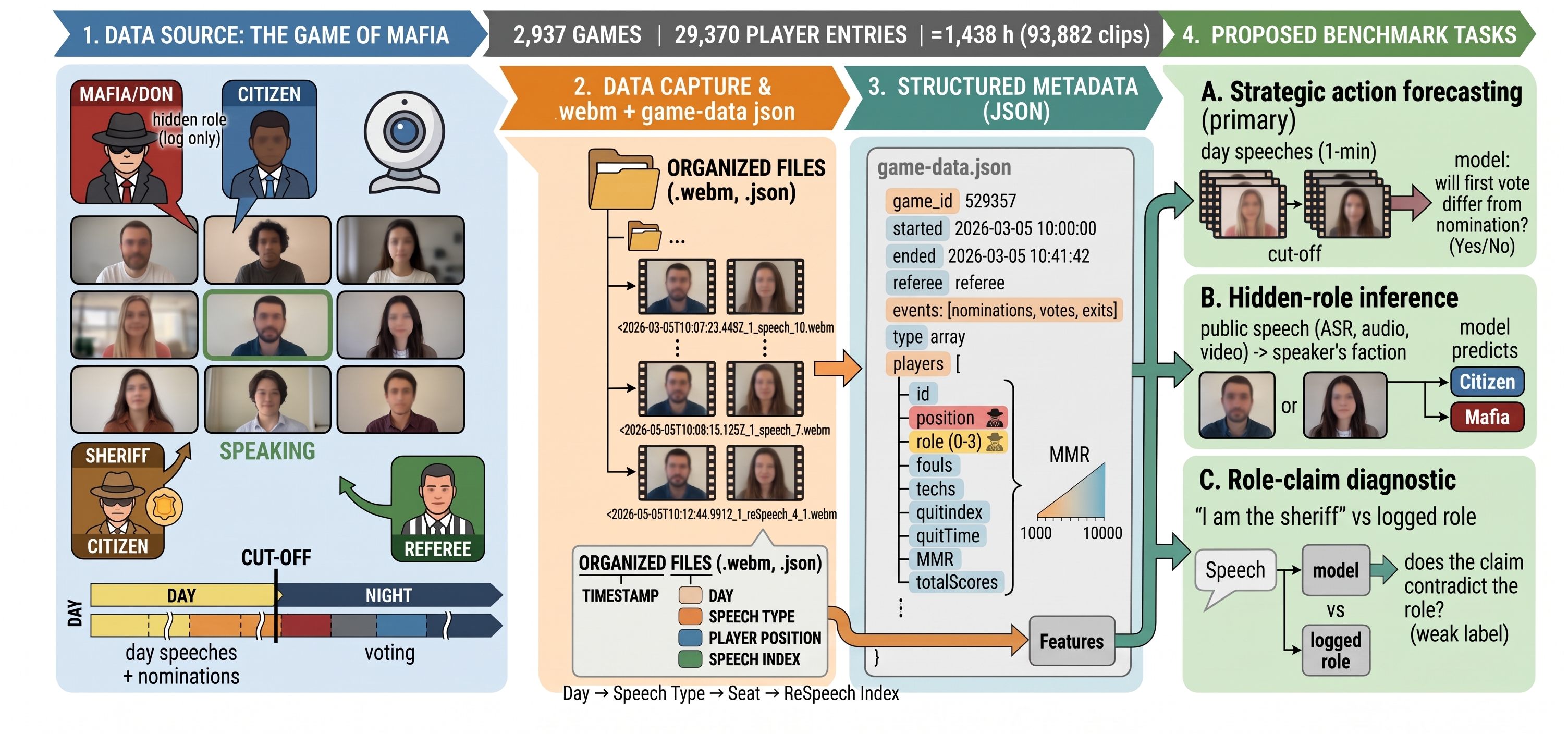}
\caption{Mafia-MD links speaker-side recordings and public events to a subsequent recorded choice. Models observe the discussion before voting and predict whether the first vote differs from the participant's nomination. The diagram includes the full game record and supplementary role diagnostics; hidden roles and post-game fields are excluded from forecasting inputs. Faces are synthetic illustrations.}
\label{fig:overview}
\end{figure*}

\textbf{Mafia-MD} provides this setting through naturally occurring online Mafia games (Figure~\ref{fig:overview}). Ten participants discuss, nominate candidates and then vote. Speaker-side recordings and transcripts are linked to the public game history and to individual nominations and votes. For 26,235 eligible decisions, the benchmark asks whether the first vote will differ from the participant's earlier nomination. The nomination anchors the forecast to an observed action; the vote supplies the outcome. Both come from platform logs, rather than an annotator's interpretation of intent.

The target is deliberately specific, but the modeling problem is reusable: learn representations of an ongoing interaction that help predict a participant's subsequent action. The binary nomination--vote relationship gives the same prediction question across ballots with different candidate sets. Public events constrain the choices, individual speech may express commitments, and the surrounding discussion supplies additional context. Comparing models at a shared pre-vote boundary measures the predictive value of these inputs. Within-count evaluation further compares decisions with equal numbers of candidates, preventing ballot-size ranking alone from producing a gain.

For computer vision, the key link is between participant-aligned media and a later action recorded independently of the media. The target is not produced by a visual encoder or an annotator interpreting the clip: it supplies external supervision for representations of the preceding interaction. Repeated appearances support within-person temporal modeling; speaker alignment supports grounding visual behavior in speech; public events supply the state against which added predictive value is measured. Recordings contain the active speaker's webcam and microphone, without listener reactions. The released embeddings support comparisons of the provided representations under this protocol.

Our results establish useful reference points. Target speech and the complete expanded-context branch improve strong tabular predictors on two cohorts. Visual representations respond to some observable behavior and reflect recording conditions, but the tested pipelines do not consistently convert this content into better forecasts. Matched input controls and an exploratory test on unseen account groups delimit the supported discussion gains.
Mafia-MD is a dataset and benchmark contribution comprising:
\begin{enumerate}[leftmargin=*,itemsep=1pt,topsep=2pt]
\item \textbf{An event-linked multimodal resource.} Participant-aligned recordings, transcripts and public histories connect group discussion to logged individual actions. The public data release provides embeddings and clip metadata.
\item \textbf{A forecasting protocol and strong predictive references.} A pre-vote observation boundary, tabular and learned discussion baselines, paired comparisons, and two game-disjoint cohorts support evaluation of incremental predictive value. Matched inputs and frozen-model account checks distinguish the full-branch results from narrower attribution and generalization claims.
\item \textbf{A diagnostic visual benchmark.} Behavioral and capture-condition probes, within-person processing, temporal heads and matched frame/adaptation controls test what representations capture and what they contribute to forecasting. They establish a reproducible set of comparisons for future visual interaction models.
\end{enumerate}

\section{Related work and positioning}
\label{sec:related}
\textbf{Multimodal interaction.} AMI and Social-IQ support meeting analysis and social question answering~\cite{carletta2006ami,zadeh2019socialiq}; MeetingToM examines mental states and group consensus~\cite{wang2026meetingtom}. Werewolf Among Us and the MMSI family provide persuasion annotations and participant-grounded interaction tasks~\cite{lai2023werewolf,lee2024modeling,li2026onlinemmsi,li2026omnimmsi}. Werewolf-XL studies spontaneous affect~\cite{zhang2023werewolfxl}, and Multi-speaker Attention Alignment addresses cross-modal speaker grounding~\cite{ouyang2026multi}. SIV-Bench evaluates social scenes, states and dynamics~\cite{kong2026siv}. Mafia-MD combines repeated participant observations, speaker-aligned media, public action history and a subsequent individually logged choice. This supports a forecasting interface: construct the permitted pre-action context, predict nomination--vote consistency, and score it against the later event log. Table~\ref{tab:related_datasets} contrasts the research tasks; resource scales are compared in supplementary Table 10.

\begin{table*}[t]
\centering\small
\caption{Mafia-MD evaluates a subsequent recorded choice from group discussion. The selected related resources address complementary forms of interaction understanding or future-event prediction. Full resource coverage and source-specific scales are in Supplementary Table 10.}
\label{tab:related_datasets}
\begin{tabular}{@{}p{.23\textwidth}p{.32\textwidth}p{.40\textwidth}@{}}
\toprule
Resource & Observations & Research task \\
\midrule
MMSI family~\cite{lee2024modeling,li2026onlinemmsi,li2026omnimmsi} & Person-aligned group interaction & Speaker targets, coreference, referents and identity \\
MIVA / MIDA~\cite{kang2025miva,kang2026mida} & Multi-party video and transcripts & Statement veracity and deception assessment \\
FutureOmni~\cite{chen2026futureomni} & Audio-visual context & Questions about future events \\
WereBench~\cite{song2025werebench} & Human-play multimodal Werewolf & Human-aligned strategy evaluation \\
\textbf{Mafia-MD} & \textbf{Speaker media, transcripts and public events} & \textbf{Forecast a participant's nomination--vote switch before voting} \\
\bottomrule
\end{tabular}
\end{table*}

\textbf{Forecasting and strategic behavior.} FutureOmni evaluates audiovisual future-event questions~\cite{chen2026futureomni}; Poly-Autoregressive (PAR) prediction models an agent's future behavior from its own history and other agents' states~\cite{thakkar2025par}. Mafia-MD evaluates individual choices logged after a group discussion, with public events and transcripts as explicit prediction references. Its speaker-aware transformer baseline represents participant relations, turn order and public events; its modality comparisons are reported in Sec. 5.3 and Supplementary Sec. 18. Strategic Mafia and Werewolf agents study playing strength and belief tracking~\cite{xu2024werewolfrl,li2025inmind,rahimirad2026bayesian}; forecasting human votes is a distinct evaluation objective.

\textbf{Social deduction and deception.} WereBench assesses human-aligned strategies~\cite{song2025werebench}, while MIVA and MIDA evaluate statement veracity and deception~\cite{kang2025miva,kang2026mida}. Text-based Mafia, Avalon and Diplomacy corpora support role or lie identification~\cite{deruiter2018mafiascum,ibraheem2022putting,stepputtis2023avalon,peskov2020takes}. Real-Life Trial, MU3D, DOLOS and MDPE provide audiovisual deception references~\cite{perez2015deception,lloyd2019miami,guo2023audio,cai2025mdpe}. Their psychological or truth-related labels differ from our operational action target; external deception datasets are used only for supplementary feature checks.

\section{Dataset and tasks}
\label{sec:dataset}
\textbf{Collection.} Games were recorded automatically on a Russian-language online platform from 5 March to 23 July 2026. Each game has six civilians, two mafia players, a don and a sheriff. During each day, participants take ordinary speaking turns of up to one minute and nominate candidates; voting follows the speech round. A tie triggers repeat speeches and another vote. Clips are linked by game, day and seat to public events and hidden game state. Private pre-game mafia briefings are excluded from all tasks and the release.

\begin{table}[t]
\centering\small
\caption{The corpus combines repeated participant observations with speech media and logged actions. Ordinary and repeat speeches are the in-scope subset of raw records; joint media/ASR filtering retains 93,882 clips. Hours sum their non-overlapping intervals within games. Account keys are unverified identifiers. The separate replication cohort is excluded from these corpus totals.}
\label{tab:corpus}
\begin{tabular}{@{}lr@{}}
\toprule
Games / player-seat entries & 2,937 / 29,370 \\
Account grouping keys & 2,289 \\
Raw clip records & 102,277 \\
Ordinary / repeat speeches & 91,688 / 6,099 \\
Joint media+ASR speech clips & 93,882 \\
Eligible speech coverage & $\approx$1,438 h \\
Median game duration & 41.7 min \\
Eligible forecasting decisions & 26,235 \\
\bottomrule
\end{tabular}
\end{table}

\textbf{Observation regime.} Only the active speaker's webcam stream is recorded (WebRTC video, 320$\times$180 to 1280$\times$720, with Opus audio). Listener reactions and shared gaze are unobserved. GigaAM Multilingual CTC supplies ASR~\cite{gigaam2026}; representations include E5 text~\cite{wang2024multilingual}, ImageBind audio/video~\cite{girdhar2023imagebind}, emotion-audio and EmotiEff face features~\cite{savchenko2025emotieff}. Cross-system agreement and transcription limitations are documented in Supplementary Sec. 8.

\begin{figure*}[t]
\centering
\includegraphics[width=.87\textwidth]{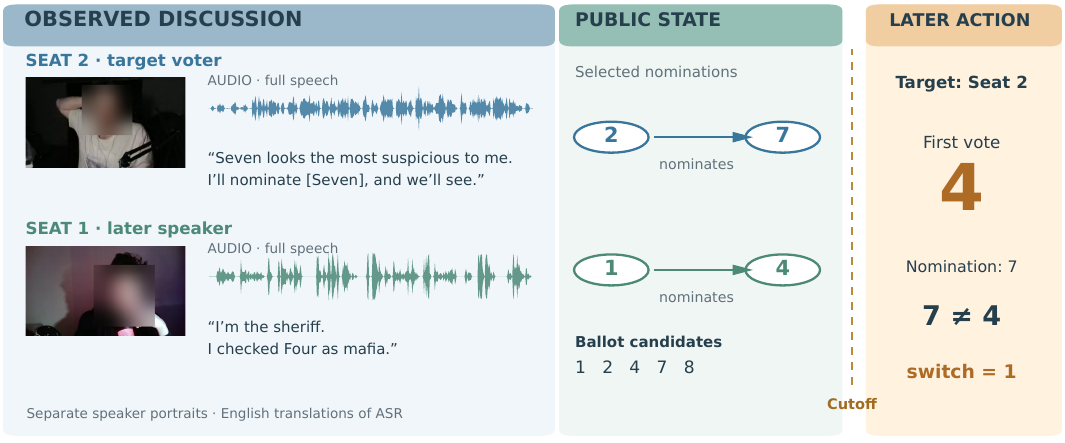}
\caption{Observed media precede the forecast target: Seat~2 nominates Seat~7 but first votes for Seat~4 ($y=1$). Two selected speakers are shown with full-speech audio envelopes and translated ASR excerpts, without word alignment. Seat~1's sheriff statement is an unverified claim; arrows denote nominations, not causal effects.}
\label{fig:real_decision_example}
\end{figure*}

\textbf{Target and eligibility.} A decision is a (game, day, voter) triple. If $n_{gdv}$ is the voter's nomination and $b_{gdv}$ their first-vote candidate, the target is
\begin{equation}
y_{gdv}=\mathbf{1}[b_{gdv}\ne n_{gdv}].
\end{equation}
A nomination does not commit a player to vote
for that candidate. The label therefore records
a difference between two observed actions,
not persuasion, deception, or a change of belief.
This binary target is defined in the same way
across ballots with different candidate sets.
Since the number of nominees still affects the
switch rate, we report within-count AUROC
alongside overall AUROC
(Sec 4 and
Supplementary Sec.9). Eligibility requires at least two valid nominees, exactly one nomination by the target voter, a first-vote event, and complete eligible ordinary speeches. Repeat speeches occur after a tied vote and are outside this horizon. The original corpus supplies 26,235 eligible decisions (Table~\ref{tab:corpus}). Switches comprise 49.41\% of the historical holdout. A separate 400-game replication cohort adds 4,544 decisions from 398 eligible games, with 50.37\% switches. Its games and media are excluded from the corpus totals. Figure~\ref{fig:real_decision_example} shows Seat~2 nominating Seat~7 and later voting for Seat~4 ($y=1$): speaker media and public events are inputs; the subsequent vote supplies the label. Further event traces and switch-rate statistics are in Supplementary Secs. 10 and 9.

\textbf{Access and intended use.} The public data package at \href{https://huggingface.co/datasets/SODA2207/MafiaMD}{SODA2207/MafiaMD} contains embeddings and clip metadata. Baseline code and result summaries accompany the release. Supplementary Table~\suppref{tab:release_inventory} lists the released artifacts and their uses.

\section{Benchmark protocol and baselines}
\label{sec:protocol}
\textbf{Evaluation hierarchy.} The primary comparison tests complete T/O predictors on historical and replication games (Table~\ref{tab:primary}). Three audits address narrower questions: matched O inputs test attribution (Table~\ref{tab:matched_main}), frozen account transfer tests robustness (Table~\ref{tab:unseen_accounts}), and matched visual inputs test added forecasting value (Figure 3c). Attribution and visual adaptation use fixed one-epoch controls; primary T/O uses validation-selected checkpoints. These protocols have different references and are not a common model ranking. Supplementary Table 9 collects their fitting recipes.


\paragraph{Information boundary.}
Prediction takes place after the ordinary-speech
round and before the first vote
(Figure~\ref{fig:overview};
example in Supplementary
Figure 8).
Models may use the day's speeches and nominations,
as well as nominations, votes, and eliminations
from earlier days. Target-day votes, later events,
hidden roles, night actions, and game outcomes
are excluded.

The platform rules place nominations during the
speech round and voting afterwards, but individual
nomination timestamps are unavailable.
We therefore reconstruct this ordering rather
than verify it for every decision.
Logged phase times support the ordering for
262 decisions in 34 games. The forecasting
sensitivity check on this subset concerns an
earlier interaction baseline, not the main T/O
models (Supplementary Sec. 12).

\textbf{Partitions and replication.} Every observation from a game belongs to one partition (Table~\ref{tab:splits}). The historical holdout has 1,783 decisions from 189 games and was inspected during development. Replication uses 398 eligible games disjoint from the original cohorts, with the original training and validation pools. Its E0 speech durations are imputed at the training median because the ASR manifest lacks exact durations. This retrospective replication tests new games from the same platform; account recurrence and prior inspection limit independent confirmation. A separate frozen-model evaluation uses 50 selected games with account groups absent from training and validation. The original corpus also contains 3,643 development-test decisions used in supplementary analyses. The target-account refit keeps that test and removes training/validation decisions from its target voters, leaving 3,013/661 decisions; other speakers can still overlap. This refit is distinct from frozen transfer (Supplementary Table 21).

\begin{table}[t]
\centering\small
\caption{Primary evaluation uses new games; the frozen account audit reuses the replication models and stack. Counts are decisions. Historical stacking uses all 3,683 validation decisions; replication uses a 1,000-decision subset. T/O checkpoint selection uses a fixed 1,000-decision subset. No fitting uses test outcomes. Supplementary protocols are described below.}
\label{tab:splits}
\fitwidth{\begin{tabular}{@{}lrrr@{}}
\toprule
Evaluation & Train & Stack fit & Test \\
\midrule
Historical holdout & 17,126 & 3,683 & 1,783 \\
Game-disjoint replication & 17,126 & 1,000 & 4,544 \\
Frozen account audit & Reused & Reused & 374 \\
\bottomrule
\end{tabular}}
\end{table}
\begin{table}[t]
\caption{O expands the context relative to T: it includes other-player transcripts and public history in its prompt. E0 already encodes public history as tabular features. Local context comprises the day, ballot, voter seat and own nomination. Table~\ref{tab:matched_main} varies the O inputs under matched fitting.}
\label{tab:branch_inputs}
\centering
\small
\fitwidth{\begin{tabular}{@{}lll@{}}
\toprule
Predictor & Speech input & Public context \\
\midrule
E0 / TabM & 13 ASR mention counts & Current + earlier events \\
T & Voter's transcript & Local context \\
O & Other players' transcripts & Current + earlier events \\
\bottomrule
\end{tabular}}
\end{table}

\textbf{Metrics and comparisons.} We report AUROC and \emph{within-count AUROC}. The latter compares switch and non-switch decisions only at the same nominee count $k$, weighting each group by its positive--negative pair count $n_k^+n_k^-$. Groups with either class absent have zero weight. A nominee-count-only predictor scores 0.5, so this metric removes gains from ranking different ballot sizes. It does not hold the exact game-day context fixed. Differences in Table~\ref{tab:primary} are reported as absolute differences in AUROC; other audits report AUROC points where indicated. Uncertainty uses 2,000 paired resamples of whole games: all compared methods share each resample. Numerical 95\% intervals are collected in Supplementary Sec. 25. Statements of a supported gain refer to a positive paired interval; intervals condition on fitted models and do not fully capture repeated-account dependence or model selection.

\begin{table*}[t]
\caption{
Trained state and discussion models outperform the evaluated zero-shot
multimodal models on both cohorts. T denotes the target participant's
transcript; O adds other-player transcripts and expanded public history.
Entries are AUROC and within-count AUROC. Final rows report paired gains
as absolute differences in AUROC. CatBoost and RealMLP use the same E0
features as TabM. Nonlinear E0 models and T/O use three-seed ensembles;
the zero-shot models use one run. Qwen3-VL receives the target transcript and video frames.
Qwen2.5-Omni, Qwen3-Omni and AffectGPT receive the transcript,
audio and video frames. Zero-shot media results use decisions with available
media. Cohorts use separately trained T/O adapters and validation-fitted
stacks. Full intervals and additional tabular baselines are reported in
Supplementary Tables 40 and
13.
}
\label{tab:primary}
\label{tab:independent_holdout}
\centering
\small
\fitwidth{
\begin{tabular}{@{}lcccc@{}}
\toprule
 & \multicolumn{2}{c}{Historical holdout}
 & \multicolumn{2}{c}{Game-disjoint replication} \\
\cmidrule(lr){2-3}\cmidrule(lr){4-5}
Model & AUROC & Within-count & AUROC & Within-count \\
\midrule
E0, logistic regression & 0.705 & 0.632 & 0.694 & 0.621 \\
\quad + T & 0.742 & 0.685 & 0.729 & 0.668 \\
\quad + T + O & 0.764 & 0.729 & 0.754 & 0.706 \\
\midrule
E0, CatBoost (boosted trees) & 0.717 & -- & 0.707 & -- \\
E0, RealMLP (neural network) & 0.713 & -- & 0.703 & -- \\
E0, TabM & 0.721 & 0.656 & 0.709 & 0.642 \\
\quad + T & 0.749 & 0.695 & 0.735 & 0.677 \\
\quad + T + O & 0.764 & 0.730 & 0.753 & 0.708 \\
\midrule
\multicolumn{5}{l}{\textit{Zero-shot multimodal models}} \\
Qwen3-VL-8B & 0.560 & 0.535 & 0.575 & 0.547 \\
Qwen2.5-Omni-7B & 0.534 & 0.540 & 0.552 & 0.559 \\
Qwen3-Omni-30B-A3B-Instruct
    & 0.558 & 0.507 & 0.579 & 0.540 \\
AffectGPT & 0.502 & 0.505 & 0.500 & 0.494 \\
\midrule
T gain over TabM
    & +0.0277 & +0.0390 & +0.0253 & +0.0349 \\
O gain over logistic + T
    & +0.0218 & +0.0446 & +0.0247 & +0.0383 \\
O gain over TabM + T
    & +0.0150 & +0.0347 & +0.0183 & +0.0311 \\
\bottomrule
\end{tabular}
}
\end{table*}

\textbf{Public-state and language references.} E0 contains 118 features: structure, 13 ASR-derived seat-mention counts, current nominations and earlier public events. It includes shallow text features, but no learned speech representation. Logistic regression, CatBoost, LightGBM, XGBoost, RealMLP and TabM use these same features and training split. TabM~\cite{gorishniy2025tabm} is selected by validation AUROC; nonlinear models average three seeds. A speaker-aware transformer reads E5 speech tokens, optionally ImageBind audio/video tokens, with participant relations, turn order and earlier events. An earlier interpretable interaction model also includes ten explicit vote-commitment phrase indicators (Supplementary Sec. 18); it is a rule-based reference, not a matched semantic-intention extractor. Zero-shot Qwen3-32B whole-day and Qwen3-VL-8B voter baselines are in Supplementary Sec. 15.

\textbf{Zero-shot multimodal references.}
We evaluate Qwen3-VL-8B, Qwen2.5-Omni-7B~\cite{qwen2025qwen25technicalreport},
Qwen3-Omni-30B-A3B-Instruct and
AffectGPT~\cite{lian2025affectgptnewdatasetmodel}
without task-specific fine-tuning.
Each model receives the target participant's transcript and local
public context. Qwen3-VL additionally receives video frames;
both Omni models and AffectGPT receive audio and video frames.
The Qwen models score Yes versus No using their next-token logit
difference. Speaker recordings are processed in 12-second windows,
and window scores are averaged.

\textbf{Fine-tuned discussion branches.} Qwen3-VL-4B~\cite{bai2025qwen3vl} uses language LoRA~\cite{hu2022lora} (rank 16) to score a switch. T reads the voter transcript and local context. O excludes that transcript and jointly adds other-player transcripts and expanded public history (Table~\ref{tab:branch_inputs}). Each branch trains on 17,126 decisions with three seeds and validation checkpoint selection. Validation-standardized seed scores are averaged. A logistic stack combines the state-model logit with T, or with T and O; components are trained separately. Historical stacking uses 3,683 validation decisions and replication uses 1,000. Exact checkpoint and regularization settings are in Supplementary Table 9 and Sec. 15.

\begin{table*}[t]
\caption{Capture-condition probes and historical forecasting results for visual representations. Blocks use different forecasting references. The face-size probe reports cross-validated $R^2$ for log face width on 1,785 validation speeches from 705 accounts. ImageBind pools the day's speeches. The other rows use voter speech. The VLM probe uses its seed-0 decision state, and its forecasting result compares four-seed frame and text ensembles. Full rows and intervals are in Supplementary Table 41.}
\label{tab:visual}
\centering
\small
\fitwidth{
\begin{tabular}{@{}lcc@{}}
\toprule
Visual representation & $\Delta$AUROC & $R^2$ face size \\
\midrule
\multicolumn{3}{@{}l}{\emph{Added to linear E0: public events + ASR mentions (historical holdout)}} \\
EmotiEff face (reference) & $-$0.0 & 0.29 \\
ImageBind video (day-pooled) & $-$0.8 & 0.68 \\
V-JEPA 2.1 clip features & 0.0 & 0.64 \\
PE-Core clip features & +0.1 & 0.70 \\
V-JEPA within-person change & $-$0.2 & 0.02 \\
PE within-person change & +0.2 & 0.05 \\
\midrule
\multicolumn{3}{@{}l}{\emph{Added to the fine-tuned text VLM (four-seed ensembles)}} \\
Fine-tuned VLM, frames & +0.3 & 0.04 \\
\bottomrule
\end{tabular}

}
\end{table*}

\textbf{Visual comparisons.} Frozen ImageBind, V-JEPA 2.1 and PE-Core representations~\cite{girdhar2023imagebind,assran2025vjepa2,murlabadia2026vjepa21,bolya2025perception} are evaluated through linear additions, within-person differences and temporal heads. The historical four-seed VLM comparison uses validation-selected checkpoints (Table~\ref{tab:visual}). The two-cohort adaptation audit instead fixes one epoch and three seeds. Its reference, $T_{\mathrm{audit}}$, averages transcript-plus-public-context VLM scores without an E0 or TabM stack. It varies 8/32 frames, visual LoRA and resolution under shared inputs and training decisions (Figure 3c). Supplementary Secs. 20 and 21 give preprocessing, the frame/adaptation audit and temporal models.

\section{Results}
\label{sec:results}
\begin{figure*}[t]
\centering
\includegraphics[width=0.91\textwidth]{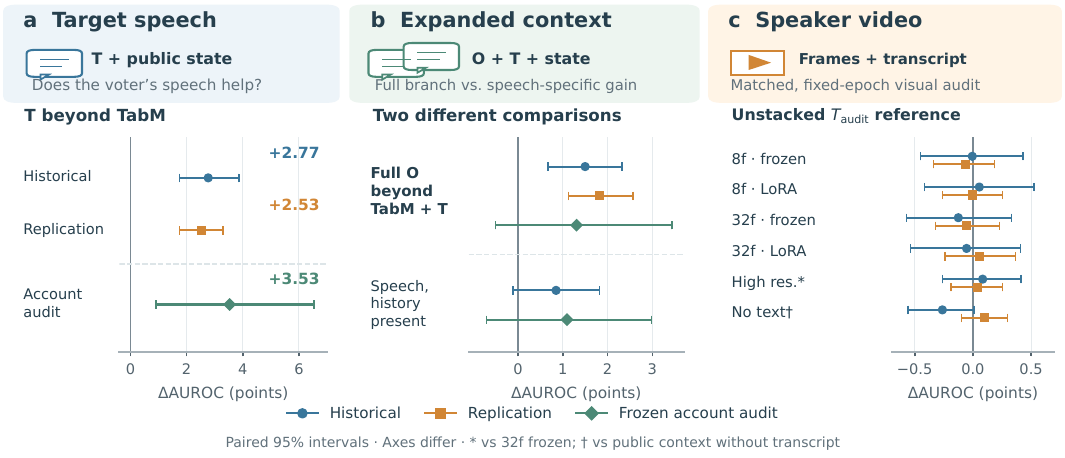}
\caption{Target-transcript and expanded-context branches improve forecasting
over the state baseline. (a) T beyond TabM. (b) The full O branch
beyond TabM+T and the matched conditional increment from other-player
speech with prior-day history present. The matched speech increment is
positive on the game-disjoint replication cohort, while its historical
interval includes zero. (c) Visual additions under the matched
adaptation audit. Bars show paired 95\% game-bootstrap confidence
intervals. The comparisons use different references and fitting
protocols; see the text and supplementary material for details.}
\label{fig:forecast_summary}
\end{figure*}
\subsection{Discussion improves strong state-based forecasts}
\label{sec:results_primary}

CatBoost, RealMLP and TabM outperform logistic E0 in point AUROC on both cohorts (Table~\ref{tab:primary}). The learned discussion predictors are therefore compared with boosted-tree and neural state models, not only a linear baseline.

Figure~\ref{fig:forecast_summary} summarizes the main comparisons. Adding T to TabM yields 0.749 historical and 0.735 replication AUROC, gains of 2.77 and 2.53 points supported by paired intervals. Adding the full O branch gives another 1.50 and 1.83 points, reaching 0.764 and 0.753. The O gains also persist within nominee-count groups (+3.47 and +3.11 points), excluding an explanation based only on ranking ballot sizes. These are comparisons of the complete branches; their more specific attribution is examined in Sec. 5.2.


\textbf{Zero-shot multimodal forecasting.}
All evaluated zero-shot models score below the trained state and
discussion baselines (Table~\ref{tab:primary}).
Qwen3-Omni improves overall AUROC over Qwen2.5-Omni on both cohorts,
but has lower within-count AUROC.
On matched decisions, adding audio and video to Qwen2.5-Omni changes
AUROC by $+0.0315$ historically and $+0.0252$ on replication.
Adding frames to Qwen3-VL changes it by $+0.0132$ and $-0.0002$.
These point estimates lack paired confidence intervals;
the joint audio--video comparison does not isolate either modality

\textbf{Within-game-day ranking.}
We compare switch and non-switch decisions within the same game
and day, so each pair shares the discussion and ballot.
Pair-weighted AUROC increases from $0.623$ to $0.664$ to $0.713$
on the historical holdout and from $0.612$ to $0.670$ to $0.715$
on replication for TabM, TabM+T and TabM+T+O, respectively.
The O-branch gains are $0.0483$ (95\% paired game-bootstrap CI:
$[0.0219, 0.0749]$) and $0.0449$ ($[0.0261, 0.0632]$).
Across the same 353 historical and 907 replication game-days
containing both outcomes, giving each day equal weight yields
macro AUROCs of $0.653$, $0.689$ and $0.725$ historically,
and $0.636$, $0.681$ and $0.722$ on replication.
The corresponding O gains remain positive at $0.0354$
($[0.0097, 0.0606]$) and $0.0411$ ($[0.0228, 0.0585]$),
showing that the improvement persists under equal weighting
of game-days.
These comparisons evaluate participant ranking within a shared
interaction and do not isolate the contribution of other-player speech.

\subsection{What the discussion gains establish}
\label{sec:attribution}
\label{sec:results_context}
\textbf{What drives the expanded branch?}
All three individual O seeds improve the original logistic E0+T stack.
A fourth T seed and a no-speech day branch do not reproduce this gain
(Supplementary Table 42).
We vary other-player speech and prior-day history within the same
O architecture, using fixed one-epoch checkpoints and the same
validation subset (Table~\ref{tab:matched_main}).
With history present, adding other-player speech changes AUROC by
$+0.0085$ on the historical holdout
(95\% paired game-bootstrap CI: $[-0.0011, 0.0182]$)
and by $+0.0138$ on the game-disjoint replication cohort
($[0.0073, 0.0207]$).
The matched comparison supports a positive conditional speech increment on replication, while the historical estimate remains uncertain.

\begin{table}[t]
\centering
\small
\caption{
Matched O-branch comparisons show a positive conditional speech
increment on the game-disjoint replication cohort; the historical
estimate remains uncertain. Rows are complete TabM+T+O stacks with
other-player speech and prior-day history varied in O. The O models
use the same architecture, fixed one-epoch checkpoints and three-seed
ensembles. A separate logistic stack is fitted for each configuration
on the same 1,000 validation decisions. E0 retains public history and
shallow ASR features in every row. Gains are absolute differences in
AUROC; 95\% paired game-bootstrap intervals are reported in
Supplementary Table 38.
}
\label{tab:matched_main}
\begin{tabular}{@{}llcc@{}}
\toprule
Speech in O & History in O & Historical & Replication \\
\midrule
Absent  & Absent  & 0.7515 & 0.7360 \\
Present & Absent  & 0.7604 & 0.7532 \\
Absent  & Present & 0.7518 & 0.7366 \\
Present & Present & 0.7603 & 0.7504 \\
\midrule
\multicolumn{2}{@{}l}{Speech gain, history present}
    & +0.0085 & +0.0138 \\
\multicolumn{2}{@{}l}{History gain, speech present}
    & $-0.0001$ & $-0.0028$ \\
\bottomrule
\end{tabular}
\end{table}

Even with both inputs absent, O retains current-day nominations, speaking order and the ballot. This row includes an O predictor and is not TabM+T alone. The audit therefore measures conditional input increments within O, rather than the full benefit of adding O to TabM+T.

\textbf{Dependence on participant references.} Replacing seat references with [N] reduces seed-0 transcript AUROC from 0.743 to 0.684, lowers within-count AUROC by 9.0 points and removes nearly all of its stacked gain over E0. The model depends on identifying the participants discussed. Masking also breaks coreference and explicit voting intentions, so it does not isolate a particular reasoning mechanism. The observed text gain rises with training-set size, though seed counts differ (Supplementary Tables 17 and 18).

\begin{table}[t]
\centering
\caption{Frozen models retain a target-transcript gain on unseen account groups; the additional O gain is uncertain. The cohort contains 374 decisions in 50 selected historical games, with no account group appearing in training or validation. Changes are AUROC points. Intervals and selection scope: Supplementary Table 39.}
\label{tab:unseen_accounts}
\small
\begin{tabular}{lcc}
\toprule
Model & AUROC & Within-count AUROC \\
\midrule
TabM & 0.741 & 0.659 \\
TabM+T & 0.777 & 0.708 \\
TabM+T+O & 0.790 & 0.736 \\
\midrule
T vs. TabM & +3.53 & +4.94 \\
O vs. T & +1.31 & +2.77 \\
\bottomrule
\end{tabular}
\end{table}
\textbf{Frozen-model robustness.} Applying the replication models and stack without refitting retains a 3.53-point T gain with a positive paired interval on the 157 unseen target-account groups; the O increment remains uncertain (Table~\ref{tab:unseen_accounts}). Separate game- and account-cluster resampling support this distinction. Final selection followed a fixed game-ID hash order among eligible account-disjoint games. Prior historical inspection still makes this an exploratory check. Selection details and the distinct reduced-training refit are in Supplementary Secs. 17 and 24.

\subsection{The visual audit finds no stable added gain}
\label{sec:visual}

The visual audit asks whether representations respond to behavior, reflect capture conditions, and improve forecasts. These are separate measurements: successful behavioral or capture-condition probes do not establish predictive utility. Forecasting additions use linear E0 or an unstacked transcript reference, not the complete TabM+T+O stack.

\textbf{Behavioral responsiveness.} Training/validation checks detect aligned audiovisual signals: mouth opening correlates with same-clip loudness (median $r=0.11$, versus 0.00 after temporal shifting), and audio-detected laughter windows raise EmotiEff happiness by 0.8 standard deviations relative to speech windows in the same clips. These feature-level controls support behavioral responsiveness and audiovisual alignment; they do not test vote prediction (Supplementary Sec. 21).

\textbf{Capture conditions.} On the common probe pool, ImageBind, V-JEPA and PE-Core predict log face width with $R^2$ of 0.64--0.70 (Table~\ref{tab:visual}). Within-person differences do not establish a forecasting gain. These diagnostics use unlabeled visual references from earlier-starting games that can cross partitions (Supplementary Sec. 21). The primary T/O comparisons do not use these references.

\textbf{Multimodal sequence baseline.} The speaker-aware transformer reaches 0.700 historical AUROC with text tokens, 0.687 with audio, 0.701 with video and 0.699 with all three (means over three seeds). Its paired seed-ensemble comparison does not establish an audiovisual increment over text (Supplementary Sec. 18). The separately fine-tuned, checkpoint-selected VLM comparison adds +0.30 points from frames on the historical holdout, with an interval spanning zero; its four-seed result and checkpoint sensitivity are in Supplementary Table 16.

\textbf{Adaptation under matched inputs.} Across historical and replication cohorts, increasing frame counts, adapting the visual encoder and raising resolution do not yield consistent gains over matched transcript controls (Figure 3c). Additional temporal-head and reduced-training results are reported in Supplementary Secs. 17 and 20.

\textbf{Interpretation of the visual result.} The visual findings apply to the tested models and speaker-side recordings, whose quality and limited observational coverage constrain interpretation (Supplementary Sec. 21).

\section{Discussion and limitations}
\label{sec:discussion}
\textbf{Research uses.} A visual interaction model can be evaluated at three levels here: whether it tracks observable behavior, whether it reflects capture conditions, and whether it improves the forecast of a later action. Shared decision keys and partitions let temporal, speech-aligned and fusion models use the same prediction targets and public-state references. The released embeddings support comparisons of the provided representations. \textbf{Scope of the behavioral claim.} Nomination–vote mismatch measures consistency between logged actions, not deception, persuasion or belief change. Model gains establish predictive value, not causal effects or implicit social reasoning. Within-count AUROC controls ballot size, but not all game-day factors. \textbf{Validation and transfer.} Evidence covers new games from one platform and an exploratory account-disjoint check, not verified new people or other domains. Event ordering is verified on 262 decisions; transcripts are not manually validated, and the fine-tuned branches use one ASR system. These are limits to the evidence, alongside the reconstructed temporal boundary in Sec.~\ref{sec:protocol}.  \textbf{Ethics and privacy.}
The study was approved by an institutional ethics committee.
All recorded participants were adults. Account keys are pseudonymous.
The public feature manifest omits platform account identifiers.
The release documentation prohibits identifying participants or linking
representations to real identities (Supplementary Sec.~\suppref{sec:release}).

\section{Conclusion}
\label{sec:conclusion}
\textbf{Mafia-MD} provides a benchmark for forecasting logged individual actions from multimodal group discussion. Its value lies in the linkage between participant observations, public context and subsequent choices, together with a defined evaluation protocol. Learned discussion branches improve strong state-based predictors; the visual audit shows that measured behavioral responsiveness and capture-condition signals do not ensure an added forecasting gain in the tested pipelines. These findings establish both useful predictive references and a concrete objective for future visual models: improve prediction of subsequent actions beyond the tested speech and public-state representations.

{\small
\bibliographystyle{ieeenat_fullname}
\bibliography{main}}
\ifdefined\COMBINEDSUPP
\ifdefined\COMBINEDSUPP
\else

\documentclass[10pt,twocolumn,letterpaper]{article}

\usepackage[pagenumbers]{cvpr}      


\ifdefined\XeTeXrevision
  \usepackage{fontspec}
  \setmainfont{texgyretermes}[Extension=.otf,
    UprightFont=*-regular, BoldFont=*-bold,
    ItalicFont=*-italic, BoldItalicFont=*-bolditalic]
\else
  \usepackage[T1]{fontenc}
\fi


\newcommand{\red}[1]{{\color{red}#1}}
\newcommand{\todo}[1]{{\color{red}#1}}
\newcommand{\TODO}[1]{\textbf{\color{red}[TODO: #1]}}

\emergencystretch=2em







\usepackage{enumitem}
\newsavebox{\fitwidthbox}
\newcommand{\fitwidth}[1]{\sbox{\fitwidthbox}{#1}%
  \ifdim\wd\fitwidthbox>\linewidth\resizebox{\linewidth}{!}{\usebox{\fitwidthbox}}\else\usebox{\fitwidthbox}\fi}
\usepackage{varwidth}
\newcommand{\fitwidthv}[1]{\sbox{\fitwidthbox}{\begin{varwidth}{\maxdimen}\centering #1\end{varwidth}}%
  \ifdim\wd\fitwidthbox>\linewidth\resizebox{\linewidth}{!}{\usebox{\fitwidthbox}}\else\usebox{\fitwidthbox}\fi}

%
\definecolor{cvprblue}{rgb}{0.21,0.49,0.74}
\usepackage{xr-hyper}
\usepackage[pagebackref,breaklinks,colorlinks,allcolors=cvprblue]{hyperref}

\def\paperID{} 
\def\confName{CVPR}
\def\confYear{2027}

\title{Mafia-MD: Forecasting Human Decisions from Multimodal Group Discussion}

\author{Anonymous Authors\\
Anonymous Institution}

\externaldocument[main-]{references/main}[main.pdf]
\begin{document}
\setcounter{section}{7}
\setcounter{table}{9}
\setcounter{figure}{2}
\fi

\newcommand{\mainref}[1]{\ifdefined\COMBINEDSUPP\ref{#1}\else\ref{main-#1}\fi}
\clearpage
\setcounter{page}{1}
\renewcommand{\thepage}{S\arabic{page}}
\onecolumn
\section*{Supplementary material}
\label{sec:supp}

Table~\ref{tab:evidence_map} maps the principal comparisons to their reference models, fitting procedures and research questions. The primary benchmark measures gains from complete discussion branches; the matched audit tests their input components; the visual audit tests additions to specified references; and the frozen-model audit tests transfer to unseen account groups. Table~\ref{tab:tabular_baselines} gives the full tabular comparison, Secs.~\ref{sec:suppl_video_e2e} and~\ref{sec:suppl_video} give the visual audit, and Sec.~\ref{sec:factor_account_audit} gives the matched-input and frozen-model results. Numerical intervals for the main results are collected in Sec.~\ref{sec:main_ci}. Additional role endpoints use separate observation horizons and do not support the primary forecasting claims.

\begin{table}[h]
\centering\small
\caption{Different comparisons answer different questions. All entries refer to existing experiments; scores should be compared within a row's protocol. A validation stack combines separately fitted predictors. Account keys are pseudonymous, not verified identities.}
\label{tab:evidence_map}
\begin{tabular}{@{}p{.20\textwidth}p{.23\textwidth}p{.24\textwidth}p{.25\textwidth}@{}}
\toprule
Comparison / reference & Training and checkpoint & Validation stack / evaluation & Question answered \\
\midrule
Primary T/O gains over TabM, then TabM+T & 17,126 decisions; three seeds; half/full epoch chosen on validation & 3,683 historical or 1,000 replication decisions; historical and replication tests & Does each complete branch improve the state-based forecast? \\
Matched frames versus $T_{\mathrm{audit}}$ & 17,126 decisions; three seeds; one epoch & No E0 stack; historical and replication tests & Do frames or visual adaptation add to a matched transcript model? \\
Matched O speech $\times$ history & Original training split; three seeds; one epoch & 1,000 validation decisions; historical holdout and game-disjoint replication & Which O input adds information with the other held fixed? \\
Target-account refit & 3,013 decisions after target-account exclusion; two VLM seeds & 661 decisions; 3,643 test decisions & What happens when training accounts and training size both change? \\
Frozen account audit & Existing replication-series models trained on 17,126 decisions; no refit & Existing 1,000-decision stack; 374 decisions in 50 games & Do fitted predictors retain their gains on unseen account groups? \\
\bottomrule
\end{tabular}
\end{table}

\section{Source schema and media linkage}
\label{sec:schema}

\begin{table}[h]
\caption{Mafia-MD adds recorded subsequent actions to the supervision available in multimodal interaction resources, enabling evaluation at a defined pre-vote boundary. Counts use source units and are not directly interchangeable. Mafia-MD's approximately $1{,}438$ h is the within-game union of eligible speech-clip intervals, not full-game wall-clock duration.}
\label{tab:related_datasets_full}
\centering
\resizebox{\textwidth}{!}{%
\begin{tabular}{l l l l l}
\toprule
Resource & Setting & Primary supervision & Modalities & Scale reported by source \\
\midrule
AMI~\cite{carletta2006ami} & Meetings & Dialogue acts, summaries & video, audio, text & 100 h \\
Social-IQ~\cite{zadeh2019socialiq} & Social situations & Multimodal QA & video, audio, text & 1,250 situations \\
\midrule
Werewolf Among Us~\cite{lai2023werewolf} & Social deduction & Persuasion strategies, outcomes & video, dialogue & 199 games / 26,647 annotations \\
MMSI task family~\cite{lee2024modeling,li2026onlinemmsi,li2026omnimmsi} & Werewolf-based interaction & Target, coreference, referent, identity grounding & raw video, audio, dialogue & WwAU / Ego4D resources \\
Werewolf-XL~\cite{zhang2023werewolfxl} & Nine-player Werewolf & Spontaneous affect & video, audio, self-/observer labels & 890 min / 129 people / 131,688 clips \\
WereBench~\cite{song2025werebench} & Human-play Werewolf & Strategy alignment & video, dialogue, game state & $>$100 h / 15 rule variants \\
MIVA~\cite{kang2025miva} & Werewolf & Statement-level veracity & synchronized video, text, game state & statement-level labels \\
Avalon~\cite{stepputtis2023avalon} & Online Avalon & Roles, strategies & text, game state & 20 games / 2,384 utterances \\
MafiaScum~\cite{deruiter2018mafiascum} & Online Mafia forum & Deceptive actors & text & $>$700 forum games \\
Mafia TV show~\cite{demyanov2015detection} & Televised Mafia & Player role & video (faces) & 30 games / 270 players \\
\midrule
It Takes Two to Lie~\cite{peskov2020takes} & Online Diplomacy & Message-level lies & text & 17,289 messages / 12 games \\
Real-Life Trial~\cite{perez2015deception} & Courtroom testimony & Task-level deception & video, audio, text & 121 clips / 56 speakers \\
MU3D~\cite{lloyd2019miami} & Social descriptions & Deception labels & video, audio, text & 320 clips / 80 participants \\
DOLOS~\cite{guo2023audio} & Reality-game footage & Deception labels & video, audio, text & 1,675 clips / 213 speakers \\
MDPE~\cite{cai2025mdpe} & Deception tasks & Deception, personality, emotion & video, audio, text & $>$104 h / 193 subjects \\
\midrule
\textbf{Mafia-MD} & \textbf{10-player online Mafia (Russian)} & \textbf{Nomination--vote switch, hidden role} & \textbf{video, audio, ASR, logs} & \textbf{2,937 games / 93,882 clips / $\approx$1,438 h} \\
\bottomrule
\end{tabular}}
\end{table}


Each game directory contains a \texttt{game-data.json} record and the speech clips of the game. A clip is named \texttt{<UTC start>\_<day>\_<kind>\_<seat>[\_<repeat>].webm}, for example \texttt{2026-03-05T10:07:22.443Z\_1\_speech\_10.webm}, where the kind is an ordinary \texttt{speech}, a repeat speech \texttt{reSpeech} after a tied vote, or a pre-game \texttt{briefing} of the mafia team (day 0). The preprocessing manifest retains the source path, UTC interval, game/day/seat key, media and ASR availability, and feature paths for every record.

\paragraph{Game record fields.} The \texttt{game} block holds the identifier, UTC start and end, the referee, the game type, the configuration, and the result (0: civilians win, 1: mafia wins). Each entry of \texttt{players} holds the account identifier, \texttt{position} (seat 1--10), \texttt{role} (0 don, 1 mafia, 2 civilian, 3 sheriff), \texttt{fouls} (referee fouls, 0--3) and \texttt{techs} (technical fouls), \texttt{quitIndex} and \texttt{quitTime} (the order and time at which the player left the game, empty for survivors), \texttt{disqual} (disqualification, if any), the post-game points \texttt{totalScores}, \texttt{awardScores} and \texttt{guessScores}, and the skill rating \texttt{mmr} with its post-game change \texttt{mmrDiff}. The internal event log holds nominations and votes (\texttt{votes} with \texttt{num=0} and \texttt{num=1}), the night checks and the night shots. Only seats, exits of earlier days, nominations and votes of earlier days, and the nominations of the current day enter the public input of the primary task; roles, checks, shots, points, ratings and rating changes never do.

\paragraph{ASR agreement.} No manual transcripts exist, so the word error rate of GigaAM on the corpus is unknown. On 1,500 random ordinary speeches that also have a Whisper large-v3 transcript, the two systems differ in 32.7\% of the words of the Whisper transcript (median 27.5\% per clip), after lower-casing, removing punctuation and spelling out digits. This is disagreement between two imperfect systems on noisy conversational speech, not an error rate.

The audited denominators are deliberately separate. The current inventory contains 2,937 games, 29,370 player-seat entries, 102,277 clip records, and 97,787 in-scope ordinary or repeat speeches. The joint media/ASR eligibility filter leaves 93,882 speech clips and approximately 1,438 hours of within-game union coverage. Union hours sum non-overlapping eligible intervals within each game; they are not wall-clock game duration and are not a claim that every interval is simultaneously available in every modality.

\begin{figure}[t]
  \centering
  \includegraphics[width=\linewidth]{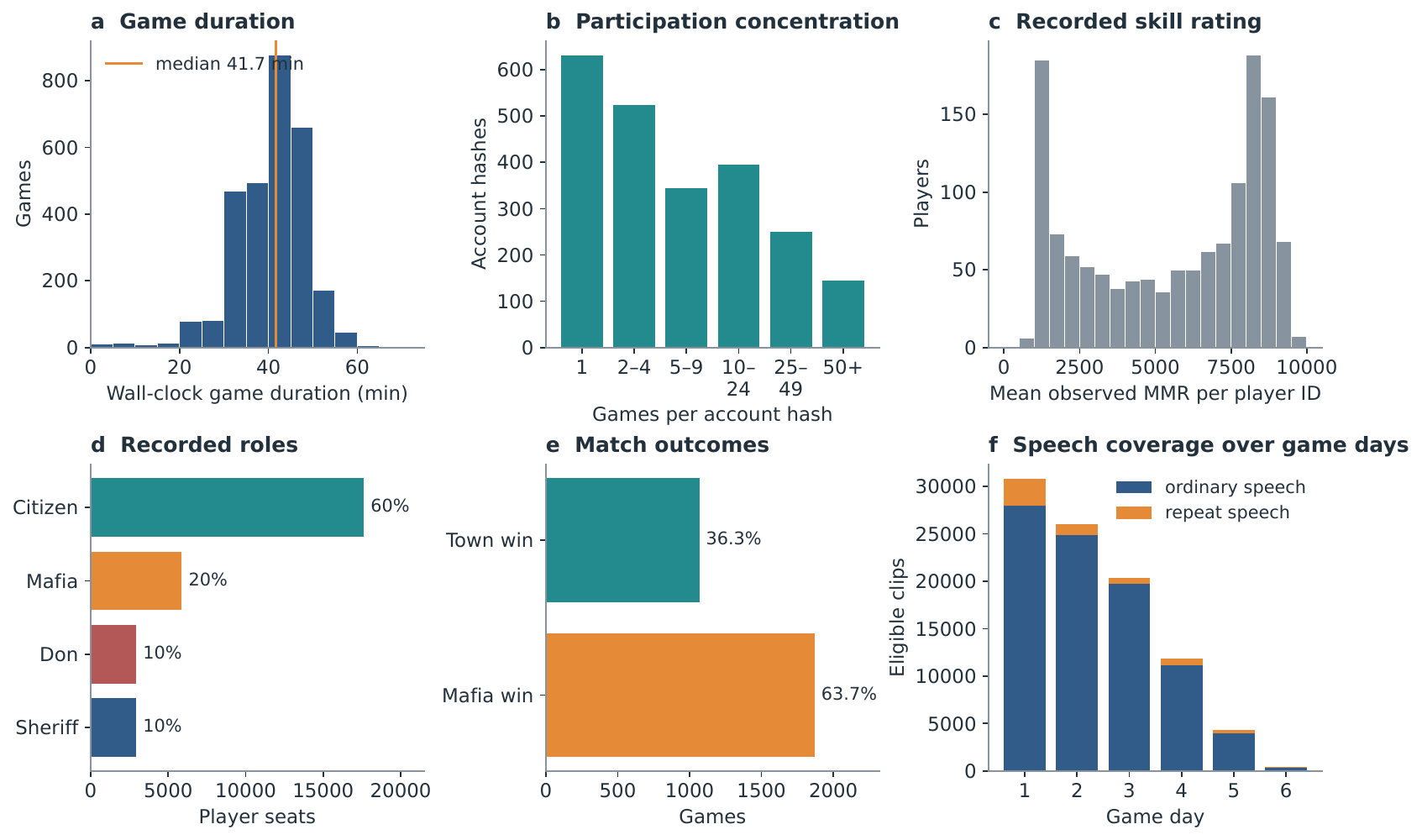}
  \caption{The corpus spans 2,937 games and repeated observations of accounts, providing longitudinal interaction data; game-disjoint partitions need not contain new participants. Account identifiers are unverified
  hashes. Skill rating (MMR) is available for 62.4\% of player seats.}
  \label{fig:supp_corpus_profile}
\end{figure}

\begin{figure}[h]
  \centering
  \includegraphics[width=.9\linewidth]{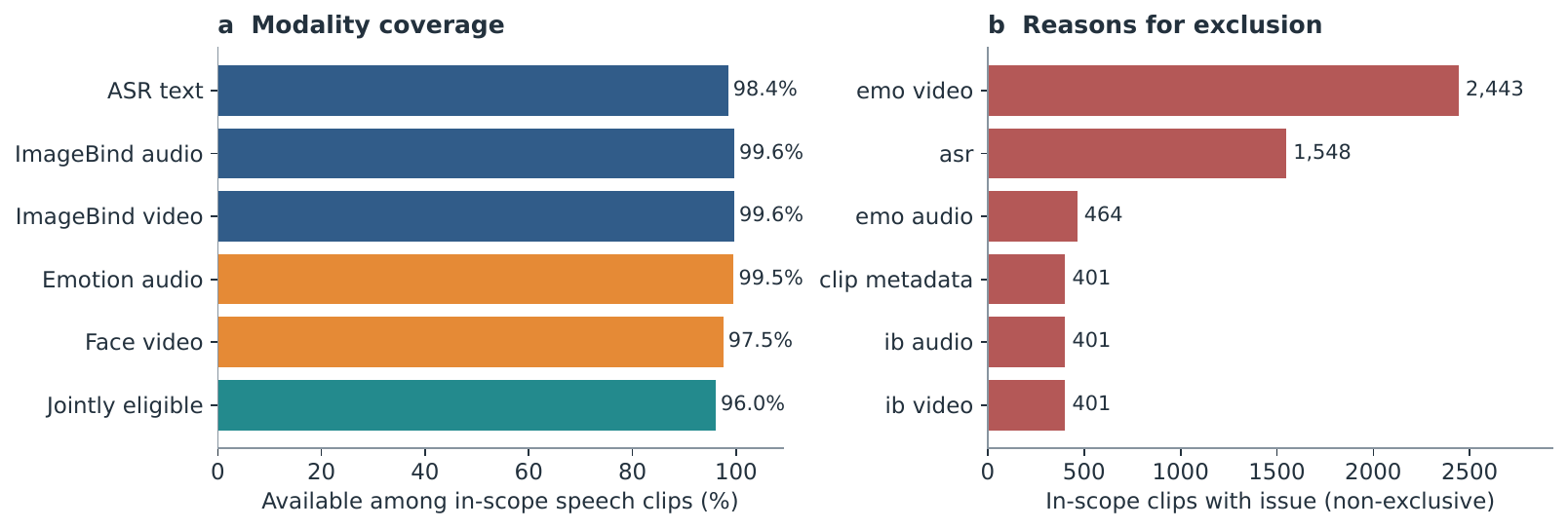}
  \caption{Joint media and ASR filtering retains 93,882 speech clips. The exclusion counts show why the raw clip inventory is larger than the usable multimodal corpus.}
  \label{fig:coverage}
\end{figure}

\subsection{Published resource}
\label{sec:release}

\paragraph{Provenance and ethics.} The games occurred naturally on an online platform.
The research team did not recruit participants or script their interactions.
All recorded participants were adults. The study was approved by an institutional ethics committee.
No separate research-specific consent procedure was conducted for this study.

\paragraph{Published artifacts.} Published artifacts comprise code, result summaries and the embedding release. This section inventories their contents independently of external project pages. The release indexes 93,882 eligible public-speech clips from the 2,937-game corpus. It contains original ImageBind audio/video vectors and per-frame GigaAM-Emo and EmotiEff arrays, together with compact clip-level arrays and a row-aligned clip manifest. The compact emotion representations concatenate the frame mean and standard deviation. The release manifest records feature recipes, file sizes and SHA-256 checksums. Private pre-game briefings are excluded.

\paragraph{Coverage and identifiers.} The clip manifest supplies row, clip, game, day, seat and speech-kind identifiers. It does not expose platform account identifiers or original local paths. Text features have explicit availability masks: query-prefix E5 covers 46,479 clips, and no-prefix E5 covers 90,691. Unavailable rows are zero-filled and must be excluded with the corresponding mask. The current package is a feature release; source recordings, transcript text, decision-level task labels and split manifests are not bundled with it. The additional 400-game replication cohort (398 games with eligible decisions) is separate from the current 2,937-game embedding inventory.

\begin{table}[h]
\centering\small
\caption{Public release inventory and supported research uses.}
\label{tab:release_inventory}
\begin{tabular}{@{}p{.31\textwidth}p{.59\textwidth}@{}}
\toprule
Artifact & Research use \\
\midrule
Embeddings and clip metadata & Compare the provided feature representations and inspect clip coverage \\
Baseline code and result summaries & Inspect the reported model configurations and comparisons \\
\bottomrule
\end{tabular}
\end{table}

\paragraph{Evaluation interface.} The experimental pipeline keys each action decision by game, day and voter, separates the public observation from the target first vote, and assigns all decisions from a game to the same partition. Sec.~\ref{sec:projection} defines the admissible input fields. Predictions are aligned by these decision keys before computing AUROC, within-count AUROC and paired game-bootstrap differences. Clip availability alone does not determine task eligibility: repeat speeches and target-day votes occur beyond the primary prediction boundary.

\paragraph{Privacy.} Account grouping in the experiments is pseudonymous, and the public feature manifest omits account keys. The release documentation prohibits attempts to identify participants or link representations to real identities.

\section{Descriptive action statistics}
\label{sec:strategy_stats}

\begin{figure}[t]
  \centering
  \includegraphics[width=.96\linewidth]{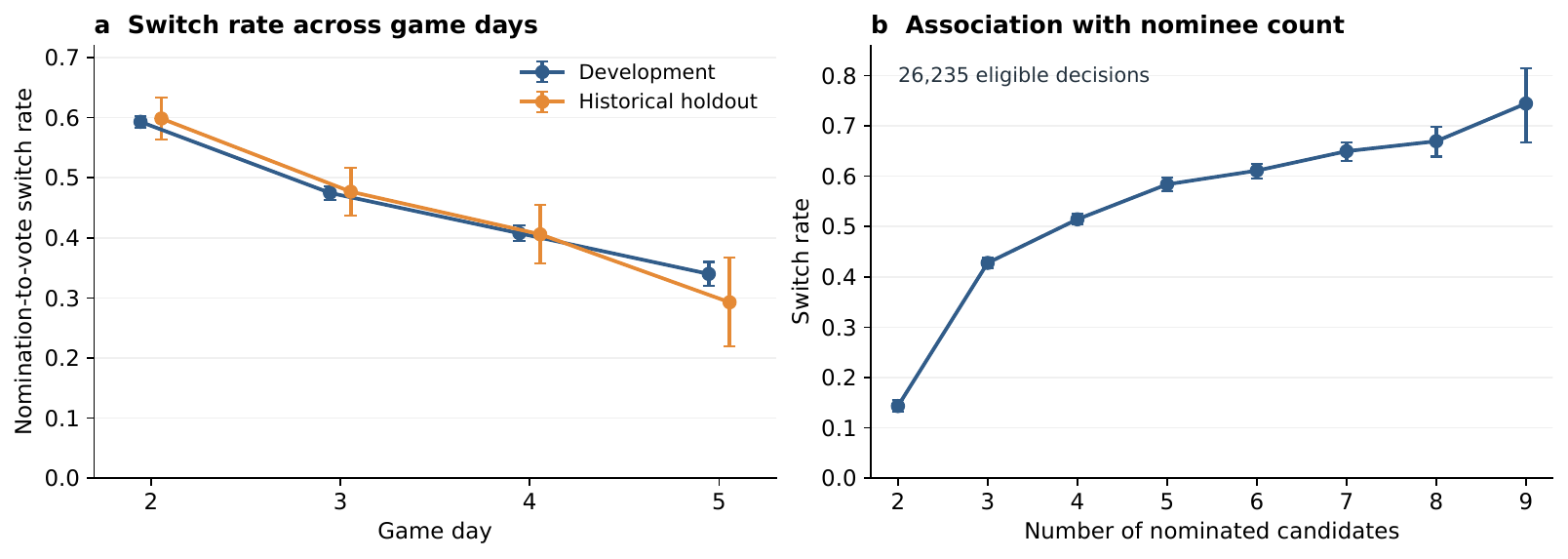}
  \caption{Switch rates vary with game day and ballot size, motivating public-state baselines and comparisons within equal-size ballots. These are descriptive associations. Error bars are game-cluster bootstrap intervals; the panels use the task-eligibility filter described in the main paper.}
  \label{fig:strategy_dynamics}
\end{figure}

Figure~\ref{fig:strategy_dynamics} reports the switch rate by game day and by the number of nominated candidates for the 26,235 task-eligible decisions. These are descriptive distributions, not causal effects of adding candidates, and the denominator is the filtered decision set rather than every raw vote.

\section{Qualitative event trace}
\label{sec:qualitative}

Table~\ref{tab:qualitative} shows an anonymized game-day trace; seat numbers are in-game positions and game/account identifiers are omitted. The English excerpts translate short contiguous spans of the Russian ASR transcript, with punctuation added for readability. Seat 4 nominates seat 10 in the public nomination record and later votes for seat 8, so this decision has target value one under the operational convention. The trace illustrates the media--event join and target construction; it does not explain the reason for the switch.

\begin{table}[t]
\centering
\small
\caption{The event trace makes the forecasting target inspectable: Seat~4 nominates Seat~10 and later votes for Seat~8, producing a switch label of one. Anonymized ASR excerpts show the discussion context, not the reason for the switch.}
\label{tab:qualitative}
\begin{tabular}{p{.15\linewidth}p{.75\linewidth}}
\toprule
Event & Observed record \\
\midrule
Speech, seat 4 & \emph{I suspect three, but I still don't want to vote for three because I want to see the sheriff first.} \\
Speech, seat 5 & \emph{We need to think hard. My argument is that three knows two is town, but is afraid to side with her because two skipped.}\\
Nomination & seat 4 $\rightarrow$ seat 10 (\texttt{num=0}) \\
First vote & seat 4 $\rightarrow$ seat 8 (\texttt{num=1}; target $=1$) \\
\bottomrule
\end{tabular}
\end{table}

\begin{figure}[t]
  \centering
  \includegraphics[width=0.85\linewidth]{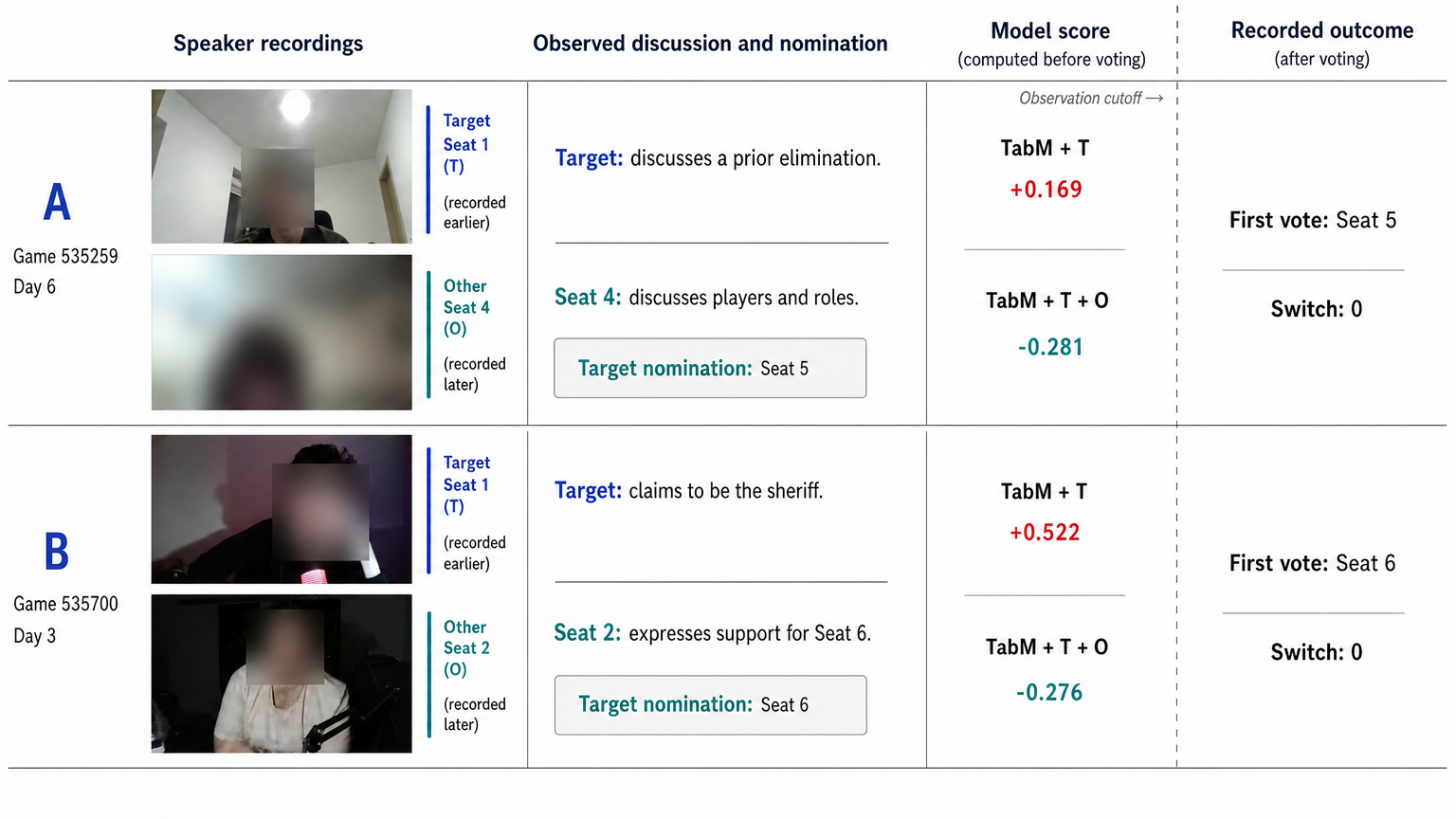}
    \caption{Expanded context reverses the switch score in two selected cases, agreeing with the recorded non-switch outcome. T uses the target transcript; O adds other-player transcripts and public context. We show face-blurred speakers, discussion summaries, nominations and first votes. Scores are raw model outputs, not probabilities; these examples illustrate behavior rather than aggregate performance.}
  \label{fig:qualitative-examples}
\end{figure}

\begin{figure}[t]
\centering
\includegraphics[width=.85\textwidth]{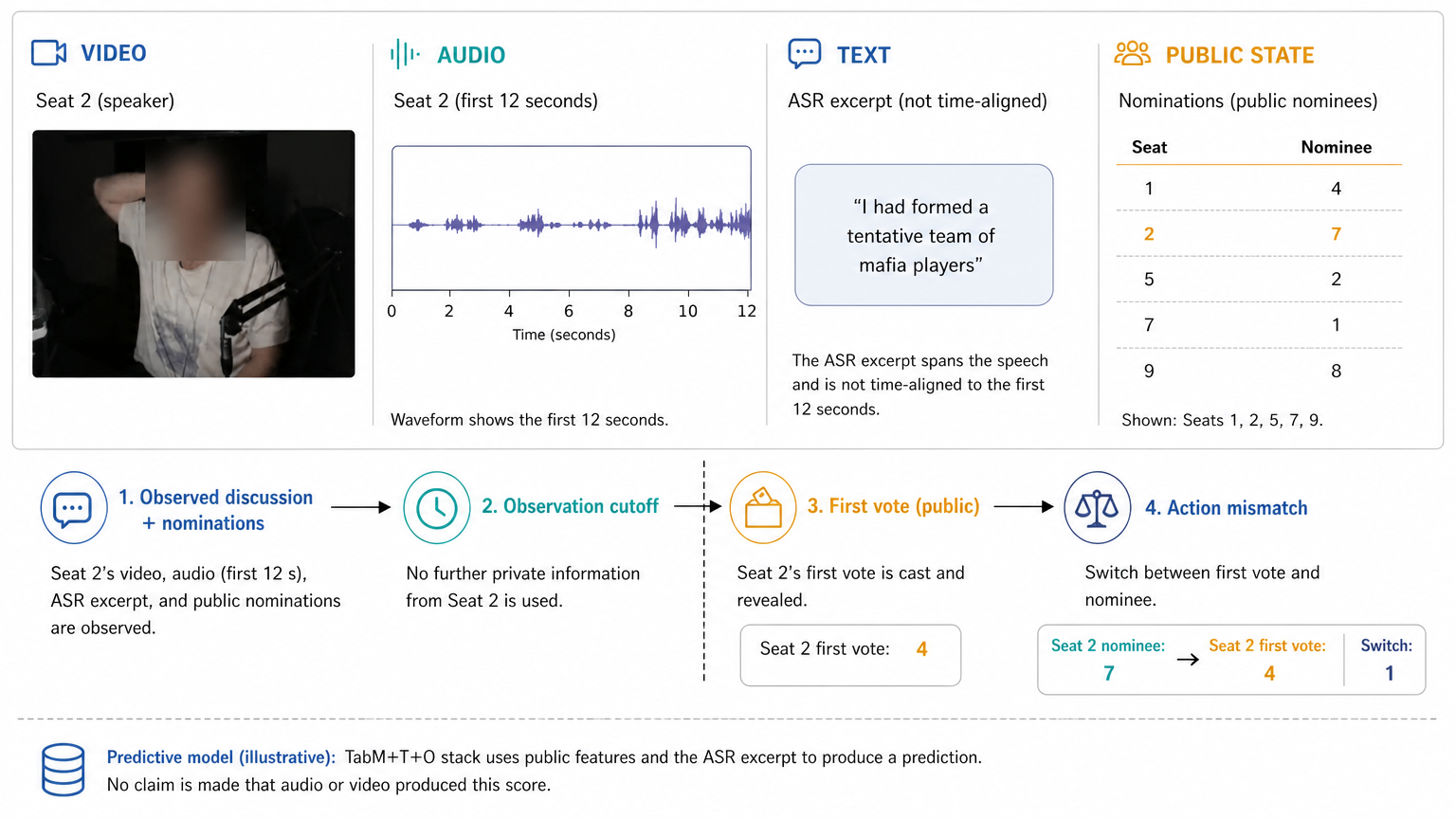}
\caption{The protocol places the media and public-state inputs before the target vote under the reconstructed phase ordering. In this illustration, the participant nominates Seat~7 and later votes for Seat~4, giving a nomination--vote switch label of one. The vote supplies an outcome for comparing representations of the preceding discussion.}
\label{fig:modalities-state}
\end{figure}

\section{Public observation projection}
\label{sec:projection}

For the primary action task, the model input projection retains public speech, ASR, day and seat structure, public nominations, and events completed before the ordinary-speech cutoff. The projection removes roles, night checks, night shots, future exits, final outcome, MMR changes, and the target first-vote choice. All clips, prefixes, and labels from one game inherit the same split. A target sample is retained only when the current operational filter finds at least two nominees, exactly one nomination by the target voter, a first-vote record, and complete eligible ordinary speech coverage for the game-day.

Event reconstruction maps \texttt{votes.num=0} to nominations and  \texttt{votes.num=1} to first-round votes, following the audited interpretation of the platform logs. The platform rules place nominations during ordinary speeches and voting after the speech round. As the logs do not provide individual event timestamps sufficient to verify this ordering for every sample, the benchmark uses a reconstructed pre-vote boundary. Sec.~\ref{sec:splits} reports a sensitivity analysis on the subset with phase times confirming the nomination–speech–vote ordering.

\section{Splits and leakage controls}
\label{sec:splits}

The historical game-disjoint holdout was formed before its roles, ASR outputs and model scores were inspected. The predictors and preprocessing for the original evaluation were reconstructed from the stored training artifacts; original feature arrays and scores matched their stored versions to floating-point precision. The holdout contains 1,783 decisions from 189 eligible games and is evaluated with 2,000 game-cluster bootstrap draws. The primary results and subsequent model comparisons use this same fixed partition, so the intervals quantify game-sampling uncertainty on the benchmark and do not constitute independent confirmation. A subgroup of target accounts that never appear in training contains 73 decisions from 40 games; the ordered interaction model scores 0.770 and the mention-count model 0.778. Sensitivity analyses give a gain of $+0.0135$ [0.0006, 0.0212] with equal weight for every game and $+0.030$ [$-0.002$, 0.059] on the 262 decisions of 34 games whose logged phase times confirm that nominations closed with the last ordinary speech and the vote followed the cutoff.

\paragraph{Game-disjoint replication.} We evaluated the fixed E0, target-voter (T) and other-player (O) recipes on a separate cohort of 400 games, disjoint by game ID from the earlier cohorts. The replication T/O adapters were trained separately from the historical adapters using the same original training split; each cohort uses its own selected checkpoints. The cohort contains 4,544 eligible nomination-to-first-vote decisions from 398 games, with 2,289 switches (50.37\%). All six T/O adapters were selected on the pre-existing validation subset; the E0+T and E0+T+O logistic stacks were fitted on the same fixed 1,000-decision validation subset. We report 2,000 paired game-cluster bootstrap replicates. The test cohort is historical (March--July 2026), not prospective or account-disjoint. The cohort was assembled retrospectively from logged games, so this evaluation is a game-disjoint replication and not a fully blinded external audit. The new and historical holdouts differ in size and in stack-training validation size (3,683 versus 1,000 decisions); the table is intended to assess replication of the result, not a perfectly matched re-run.

Table~\mainref{tab:primary} in the main paper reports both cohorts and their paired incremental gains. The transferred E0 model reproduces its original validation logits with maximum absolute error $1.7\cdot10^{-7}$. Replication speech-duration covariates are imputed at the original training median (approximately 60\,s), since exact media durations are absent from the ASR-only manifest; other features are reconstructed from the public record and ASR.

The target-account robustness protocol keeps the 3,643 decisions of the 382 development test games, whose labels were read during development, and removes from training and validation every decision whose voter is one of the 957 accounts that vote in these games (3,013 training and 661 validation decisions remain). Other speakers still overlap, and account hashes are not verified identities, so this protocol measures transfer to unseen target voters, not to unseen people in general.

\section{Metrics and uncertainty}
\label{sec:metrics}

AUROC is computed over decisions and confidence intervals resample games for the action task or accounts for the paired role task. The paired difference is recomputed within each bootstrap replicate before taking percentile limits. Average precision and log loss are secondary diagnostics. 
Decision counts and cohort eligibility are in Sec. ~\ref{sec:splits}; media coverage is in Sec. ~\ref{sec:release}; missing-media handling is in Sec. ~\ref{sec:suppl_video_e2e}.

Table~\ref{tab:evidence_map} identifies the reference and fitting policy for each principal comparison. A paired gain whose interval includes zero is described as uncertain, irrespective of the sign of its point estimate.

\section{Strong public-state baselines and speech stacking}
\label{sec:tabular_baselines}

All five nonlinear models use the same 118 E0 columns and original training split; columns constant on training are dropped. Four configurations per tree family and two per neural family are screened with seed 42 on the original validation set (Table~\ref{tab:tabular_settings}); the selected configuration is run with seeds 42--44. Tree models use learning rate 0.03, up to 5,000 iterations and 200-round validation-AUROC early stopping. RealMLP uses its internal preprocessing. TabM uses a training-fitted normal quantile transform, 16-dimensional numerical embeddings, weight decay 0.0003, and a 256-epoch cap with 24-epoch patience. Base-model probabilities are averaged over seeds. TabM has the highest ensemble validation AUROC (0.7223; Table~\ref{tab:tabular_baselines}).

\begin{table}[h]
\centering\small
\caption{All five nonlinear E0 models outperform logistic regression in point AUROC on both cohorts. TabM is selected by validation AUROC, not test performance; the table does not establish its superiority over every alternative. Top: validation ensemble AUROC and test ensemble AUROC with 95\% game-bootstrap intervals. Bottom: individual seeds. LightGBM is deterministic under the selected configuration, so its three runs coincide. Replication uses the corrected feature adapter described below.}
\label{tab:tabular_baselines}
\fitwidthv{
\begin{tabular}{@{}lccc@{}}
\toprule
Model & Validation AUROC & Historical AUROC [95\% CI] & Replication AUROC [95\% CI] \\
\midrule
Logistic regression & 0.7089 & 0.705 [0.678, 0.732] & 0.694 [0.678, 0.710] \\
CatBoost~\cite{prokhorenkova2018catboost} & 0.7195 & 0.717 [0.690, 0.742] & 0.707 [0.691, 0.722] \\
LightGBM~\cite{ke2017lightgbm} & 0.7142 & 0.715 [0.689, 0.742] & 0.705 [0.690, 0.720] \\
XGBoost~\cite{chen2016xgboost} & 0.7173 & 0.714 [0.687, 0.740] & 0.706 [0.691, 0.721] \\
RealMLP~\cite{holzmuller2024realmlp} & 0.7196 & 0.713 [0.686, 0.739] & 0.703 [0.686, 0.719] \\
TabM~\cite{gorishniy2025tabm} & 0.7223 & 0.721 [0.695, 0.747] & 0.709 [0.694, 0.724] \\
\bottomrule
\end{tabular}
\par\medskip
\begin{tabular}{@{}lcccccc@{}}
\toprule
 & \multicolumn{3}{c}{Historical per-seed AUROC} & \multicolumn{3}{c}{Replication per-seed AUROC} \\
\cmidrule(lr){2-4}\cmidrule(lr){5-7}
Model & 42 & 43 & 44 & 42 & 43 & 44 \\
\midrule
CatBoost & 0.7169 & 0.7166 & 0.7148 & 0.7069 & 0.7064 & 0.7043 \\
LightGBM & 0.7149 & 0.7149 & 0.7149 & 0.7051 & 0.7051 & 0.7051 \\
XGBoost & 0.7140 & 0.7124 & 0.7146 & 0.7054 & 0.7057 & 0.7066 \\
RealMLP & 0.7125 & 0.7123 & 0.7116 & 0.7010 & 0.7027 & 0.7002 \\
TabM & 0.7221 & 0.7195 & 0.7206 & 0.7101 & 0.7077 & 0.7072 \\
\bottomrule
\end{tabular}

}
\end{table}

\begin{table}[h]
\centering\small
\caption{Baseline selection uses a bounded validation search: four configurations per tree family and two per neural family. Unlisted tree settings use library defaults; all fits use training rows only, without train+validation refitting.}
\label{tab:tabular_settings}
\fitwidth{
\begin{tabular}{@{}lp{.54\linewidth}l@{}}
\toprule
Model & Validation candidates & Selected setting \\
\midrule
CatBoost & depth $\{4,6\}$ $\times$ L2 $\{3,10\}$ & depth 6, L2 3 \\
LightGBM & (leaves, minimum leaf samples, L2): (15,50,1), (15,100,10), (31,50,10), (31,100,1) & (15,50,1) \\
XGBoost & depth $\{3,5\}$ $\times$ minimum child weight $\{5,20\}$; L2 10, row/column sampling 0.9 & depth 3, child weight 5 \\
RealMLP & learning rate $\{0.04,0.01\}$; three 256-unit layers, batch 256, 256 epochs, no label smoothing & learning rate 0.01 \\
TabM & learning rate $\{0.002,0.0005\}$; three 256-unit blocks, $k=32$, dropout 0.1, batch 256 & learning rate 0.0005 \\
\bottomrule
\end{tabular}

}
\end{table}

\paragraph{Stacking and sensitivity.} The TabM ensemble probability is converted to a logit and combined with validation-standardized three-seed T/O scores by fixed logistic regression ($C=10^4$). Historical stacking uses 3,683 validation decisions; replication uses the existing 1,000-decision subset. No speech model is retrained. Restricting historical normalization and stacking to the same 1,000 validation IDs preserves the O gain: +1.48 [0.46, 2.47] points. The complete TabM stack differs from the logistic stack by +0.01 [$-0.32$, 0.32] points historically and $-0.07$ [$-0.25$, 0.08] on replication. The comparison is post hoc; base selection and stacking reuse validation, and game-bootstrap intervals condition on the fitted models without multiplicity correction. The updated O interval in the main tables uses bootstrap seed 20261023; the original speech-control tables retain seed 20260928. Both use 2,000 paired game resamples of the same historical cohort and fitted predictions, explaining the small difference in interval endpoints.

\paragraph{Replication adapter correction.} An audit found that 18 temporal-group columns in the earlier replication adapter were grouped by before/after, whereas training interleaves these groups within speaker categories. Reconciling the order changes replication logistic E0 from 0.6890 to 0.6942, E0+T from 0.7296 to 0.7288, and E0+T+O from 0.7529 to 0.7535. Table~\mainref{tab:primary} uses corrected predictions throughout. Historical and legacy-replication reference AUROCs reproduce to floating-point precision; original artifacts are retained.

\section{Foundation models and the voter branch}
\label{sec:suppl_fm}

This section documents the zero-shot language and vision-language models and the fine-tuned voter branch of the main paper (Table~\mainref{tab:primary}). Every model reads only public information from before the vote of the day: no roles, night actions, votes of the day or later speeches.

\paragraph{Zero-shot language model.} Qwen3-32B~\cite{yang2025qwen3} (AWQ-quantized weights, thinking disabled, greedy decoding) receives, for each game day, a short description of the rules, the nominations and first votes of earlier days, the seats that spoke on earlier days but no longer speak, the day's ASR speeches in speaking order with each nomination placed after its nominator's speech, the day's nominations and the ballot. Four answer formats were compared on the 3,683 validation decisions (Table~\ref{tab:zeroshot}): a Yes/No answer to whether the voter's vote will go to a candidate other than their nominee; the letter of the candidate the voter will vote for (``Seat $v$ nominated Seat $x$ today. Which candidate will Seat $v$ vote for in today's vote? A: Seat $c_1$, B: Seat $c_2$, \dots{} Answer with a single letter.''), scored as one minus the probability of the voter's own nominee; a JSON answer with a switch probability for every nominator of the day; and the Yes/No question after three solved training days. The letter format was selected, locked and scored once on the holdout. Stacked on the linear baselines by a logistic regression fitted on validation, it changes structure and mention counts by $+0.4$ [$-0.4$, 1.1] points and the interaction model by $+0.1$ [$-0.4$, 0.7].

\paragraph{Zero-shot vision-language model.} Qwen3-VL-8B~\cite{bai2025qwen3vl} (greedy decoding) receives a short description of the game, the day, the ballot, the voter's seat and nomination, and the voter's own speech of the day in one of four conditions: the ASR text (up to 2,500 characters), eight frames sampled evenly over the speech at 320$\times$180, both, or neither (context only). The score is the probability of the answer that means a switch, normalized over Yes and No. Three prompts were compared on 599 validation decisions from 59 games, and the one with the highest mean validation AUROC over the frames, text and frames + text conditions was selected: V1 (0.600, against 0.535 for V2 and 0.546 for V3; Table~\ref{tab:zeroshot}). With frames and transcript present, V1 reads:
\begin{quote}\small
\emph{This is an online game of Mafia with 10 players in seats 1-10: a town majority and a hidden mafia team. During each day every player gives a short webcam speech (about one minute) and may nominate one player for elimination. After all speeches every player votes for one of the nominated candidates.}

\emph{Day} $d$\emph{. Candidates nominated today: seats} $c_1, \dots, c_k$\emph{. The player in seat} $v$ \emph{nominated seat} $x$ \emph{during their speech today.}

\emph{Below are 8 frames sampled evenly in time from the webcam video of player} $v$ \emph{during that speech:} [eight frames]

\emph{Automatic speech recognition transcript of player} $v$\emph{'s speech (Russian, noisy, no punctuation):} [transcript]

\emph{Question: In today's vote, will player} $v$ \emph{vote for a candidate other than seat} $x$\emph{, the one they nominated? Answer Yes or No.}
\end{quote}
V2 asks instead whether the voter will vote for seat $x$, and V3 adds to V1 the sentence \emph{``Players do not always vote for the candidate they nominated: they may switch when the discussion turned against someone else, when their own candidate looks unlikely to be eliminated, or to hide their allegiance.''} On the holdout, the frames change the text-only model by $-1.1$ [$-3.1$, 0.9] points.

\begin{table}[h]
\centering
\small
\caption{Zero-shot prediction remains below the structured baselines, and stacking the whole-day model gives no established holdout gain. AUROC is in \%. Qwen3-32B reads the whole day's transcript and public record (validation: 3,683 decisions); Qwen3-VL-8B reads the voter's own speech with the day, the ballot and the voter's seat and nomination (validation: 599 decisions from 59 games). $^*$Selected on validation (for Qwen3-VL-8B, the prompt with the highest mean AUROC over text, frames + text and frames) and scored once on the holdout; --: not scored on the holdout. Stacked rows: logistic regression on the logit of the named linear model and the language-model score, fitted on validation (validation column: five-fold game-grouped cross-validation); $\Delta$ is the paired holdout gain over that linear model, with game-bootstrap 95\% intervals.}
\label{tab:zeroshot}
\fitwidthv{
\begin{tabular}{@{}llcc@{}}
\toprule
Model, variant & Input & Validation & Holdout [95\% CI] \\
\midrule
\multicolumn{4}{@{}l}{\emph{Qwen3-32B, zero-shot, whole day transcript (validation: 3,683 decisions)}} \\
Yes/No & day transcript & 51.0 & -- \\
Letter of the vote target$^*$ & day transcript & 55.2 & 54.4 [51.8, 57.0] \\
JSON answer & day transcript & 52.0 & -- \\
Few-shot Yes/No & day transcript & 49.0 & -- \\
\quad Letter, stacked on structure + mentions & day transcript & 68.3 & 69.4 ($\Delta$ +0.4 [$-$0.4, 1.1]) \\
\quad Letter, stacked on interaction, linear & day transcript & 69.3 & 70.2 ($\Delta$ +0.1 [$-$0.4, 0.7]) \\
\midrule
\multicolumn{4}{@{}l}{\emph{Qwen3-VL-8B, zero-shot, voter's speech (validation: 599 decisions, 59 games)}} \\
Prompt V1$^*$ & text & 60.0 & 60.3 [57.5, 63.0] \\
 & frames + text & 61.0 & 59.2 [56.4, 62.1] \\
 & frames & 59.0 & 59.4 [56.8, 61.9] \\
 & context only & 60.4 & 55.8 [52.8, 58.7] \\
Prompt V2 & text & 57.1 & -- \\
 & frames + text & 54.9 & -- \\
 & frames & 48.6 & -- \\
 & context only & 53.8 & -- \\
Prompt V3 & text & 58.8 & -- \\
 & frames + text & 56.2 & -- \\
 & frames & 48.8 & -- \\
 & context only & 62.7 & -- \\
\bottomrule
\end{tabular}

}
\end{table}

\paragraph{Fine-tuned voter branch.} Qwen3-VL-4B-Instruct~\cite{bai2025qwen3vl} receives the V1 prompt, with frames and text or with text only, and is trained to emit a single answer token, Yes for a switch, with cross-entropy on that token; its score is the difference between the Yes and No logits. LoRA~\cite{hu2022lora} adapters of rank 16 ($\alpha=32$, dropout 0.05) are placed on the query, key, value, output and MLP projections of the language model; the vision encoder and the vision-language merger are frozen. Training runs one epoch with an effective batch of 16 decisions, AdamW at learning rate $10^{-4}$, 5\% linear warm-up and cosine decay. The checkpoint after half an epoch or after one epoch is chosen by AUROC on a fixed subset of 1,000 validation decisions from 105 games. The frames + text model and its text-only control share every other setting, the order of the training data and the seed. Multi-seed scores average the validation-standardized scores of the seeds. Combinations with E0 are logistic regressions on the E0 logit and the model scores, fitted on all 3,683 validation decisions; their validation AUROC is five-fold game-grouped cross-validation. Each training stage was locked with SHA-256 hashes of its code, adapters and validation scores before its holdout labels were read, and every adapter was scored on the holdout once in that stage. These lock records document the artifacts at scoring time, not continued availability of every checkpoint: The audit retrains its own transcript reference under a fixed one-epoch budget, so all rows share identical fitting (Sec.~\ref{sec:suppl_video_e2e}). The original reported predictions and the retrained audit are separate experiment series.

\paragraph{Seed sensitivity.} Table~\ref{tab:vlm_seeds} lists full-train voter-branch results by seed, as seed averages and ensembles. The main paper reports the three-seed ensemble (seeds 0--2); the four-seed summary is included as a sensitivity analysis. With four seeds the text model reaches 0.742, frames + text 0.745 and E0 + text 0.743. The gain of the text model over E0 is $+3.7$ [2.6, 4.9] for the four-seed ensemble and $+3.3 \pm 0.9$ points per seed. Frames + text minus text is $+0.3$ [$-0.1$, 0.7] (0.0 on validation), and with E0 stacked it is $+0.29$ [$-0.01$, 0.60]. With another bootstrap seed the lower limit of this last interval is $+0.001$, so it is borderline and we do not treat a frame gain as established. Seed 1 used a half-epoch text checkpoint and a full-epoch frames checkpoint, so its frames-minus-text difference ($+1.4$ [0.4, 2.3]) also reflects training length. A two-epoch text run changes the seed-0 result by $+0.4$ [$-0.6$, 1.3].

\begin{table}[h]
\centering
\small
\caption{The voter transcript improves on E0, while the incremental frame gain is small and sensitive to the fitted seed and interval calculation. Qwen3-VL-4B uses 17,126 training decisions. Top: AUROC in \% per seed, as the per-seed mean $\pm$ s.d.\ and as seed ensembles; validation on all 3,683 decisions; holdout with game-bootstrap 95\% intervals; within count: AUROC over pairs of decisions with the same number of nominees; with E0: logistic combination fitted on validation, and $\Delta$ its paired holdout gain over E0 in points. Bottom: frames + text minus text in AUROC points, alone and after stacking with E0. Ensembles average the validation-standardized scores of the seeds. Four-seed and two-epoch rows are sensitivity analyses on the historical holdout. $^\S$Seed 1: half-epoch text checkpoint and full-epoch frames checkpoint. $^\dagger$With bootstrap seed 12345 the lower limit of the stacked interval is $+0.001$; not treated as established.}
\label{tab:vlm_seeds}
\fitwidthv{
\begin{tabular}{@{}l@{}}
\begin{tabular}{@{}lccccc@{}}
\toprule
Fine-tuned Qwen3-VL-4B, voter's speech & Validation & Holdout [95\% CI] & Within count & \begin{tabular}[c]{@{}c@{}}With E0\end{tabular} & $\Delta$ vs E0 [95\% CI] \\
\midrule
Public events + ASR mentions (E0) & 70.9 & 70.5 [68.0, 73.2] & 63.2 & -- & -- \\
\midrule
\multicolumn{6}{@{}l}{\emph{Text only}} \\
Seed 0 & 73.1 & 74.3 [71.9, 76.8] & 68.2 & 74.7 & +4.1 [3.0, 5.4] \\
Seed 1$^\S$ & 72.5 & 72.3 [69.7, 75.0] & 65.1 & 72.6 & +2.1 [1.2, 2.9] \\
Seed 2 & 73.0 & 73.7 [71.2, 76.1] & 67.3 & 73.9 & +3.3 [2.2, 4.5] \\
Seed 3 & 72.9 & 73.9 [71.3, 76.4] & 67.4 & 74.0 & +3.5 [2.4, 4.6] \\
Per-seed mean $\pm$ s.d. & 72.9$\pm$0.3 & 73.5$\pm$0.9 & 67.0$\pm$1.4 & 73.8$\pm$0.9 & +3.3$\pm$0.9 \\
Three-seed ensemble (seeds 0--2) & 73.4 & 74.1 [71.6, 76.6] & 67.8 & 74.2 & +3.7 [2.6, 4.8] \\
Four-seed ensemble (seeds 0--3) & 73.4 & 74.2 [71.7, 76.7] & 67.9 & 74.3 & +3.7 [2.6, 4.9] \\
Seed 0, 2 epochs$^\ddagger$ & 73.2 & 74.7 [72.3, 77.1] & 69.0 & 75.1 & +4.6 [3.3, 5.9] \\
\midrule
\multicolumn{6}{@{}l}{\emph{Frames + text}} \\
Seed 0 & 73.0 & 74.7 [72.3, 77.1] & 68.5 & 74.9 & +4.3 [3.1, 5.5] \\
Seed 1 & 73.1 & 73.7 [71.1, 76.1] & 67.0 & 73.9 & +3.3 [2.2, 4.5] \\
Seed 2 & 72.9 & 74.1 [71.6, 76.6] & 68.2 & 74.1 & +3.6 [2.4, 4.7] \\
Seed 3 & 73.3 & 74.1 [71.6, 76.5] & 67.7 & 74.3 & +3.8 [2.6, 5.0] \\
Per-seed mean $\pm$ s.d. & 73.1$\pm$0.2 & 74.2$\pm$0.4 & 67.8$\pm$0.6 & 74.3$\pm$0.4 & +3.8$\pm$0.4 \\
Three-seed ensemble (seeds 0--2) & 73.3 & 74.5 [72.0, 76.9] & 68.3 & 74.5 & +4.0 [2.8, 5.1] \\
Four-seed ensemble (seeds 0--3) & 73.4 & 74.5 [72.1, 76.9] & 68.3 & 74.6 & +4.0 [2.8, 5.2] \\
\bottomrule
\end{tabular}\\[8pt]
\begin{tabular}{@{}lccccc@{}}
\toprule
Frames, AUROC points & Frames $-$ text [95\% CI] & Within count & Validation & \begin{tabular}[c]{@{}c@{}}With E0,\\frames $-$ text [95\% CI]\end{tabular} & Validation \\
\midrule
Seed 0 & +0.38 [$-$0.29, 1.04] & +0.24 & $-$0.06 & +0.18 [$-$0.29, 0.64] & $-$0.10 \\
Seed 1$^\S$ & +1.39 [0.38, 2.35] & +1.96 & +0.60 & +1.26 [0.60, 1.89] & +0.75 \\
Seed 2 & +0.45 [$-$0.09, 1.07] & +0.91 & $-$0.17 & +0.22 [$-$0.15, 0.62] & $-$0.05 \\
Seed 3 & +0.24 [$-$0.37, 0.87] & +0.31 & +0.39 & +0.30 [$-$0.15, 0.75] & +0.28 \\
Per-seed mean $\pm$ s.d. & +0.61$\pm$0.52 & +0.85$\pm$0.80 & +0.19$\pm$0.36 & +0.49$\pm$0.52 & +0.22$\pm$0.39 \\
Three-seed ensembles & +0.37 [$-$0.09, 0.85] & +0.52 & $-$0.11 & +0.29 [$-$0.05, 0.63] & +0.04 \\
Four-seed ensembles$^\dagger$ & +0.30 [$-$0.11, 0.72] & +0.45 & 0.00 & +0.29 [$-$0.01, 0.60] & +0.10 \\
\bottomrule
\end{tabular}
\end{tabular}

}
\end{table}

\paragraph{Frames without the transcript.} With 5,600 training decisions and seed 0, a third model with the same settings and checkpoint reads the frames and the context without the transcript; it was locked separately and scored once. It reaches holdout AUROC 0.685 [0.657, 0.711], below E0 ($-2.1$ [$-3.7$, $-0.6$] points), and adds nothing to them ($+0.0$ [$-0.2$, 0.2]). Stacked on E0 + text (the seed-0 model of the same size), it changes AUROC by $+0.4$ [0.1, 0.7], but by $+0.3$ [$-0.3$, 0.7] within the same number of nominees, and the stacker gives the frames-only score a negative weight ($-0.36$). The negative coefficient is compatible with a suppressor effect, but does not identify whether useful score variation originates in visual input or shared public context.

\paragraph{Training data.} Table~\ref{tab:scaling} trains the voter branch on subsets of the training games with the same recipe. Averaged over seeds, the gain of E0 + text over E0 is $-0.0$ points with 3,013 training decisions (one seed), $+1.5$ with 5,600 (two seeds) and $+3.3$ with all 17,126 (four seeds); the $+3.7$ of the four-seed ensemble is a different aggregate. This is consistent with a positive data-scaling trend; with one to four seeds per size we fit no functional form. The 3,013-decision pair matches the training size of the target-account robustness protocol (Sec.~\ref{sec:suppl_ta}); its frames model scores $-0.8$ [$-1.8$, 0.2] against its text model.

\begin{table}[h]
\centering
\small
\caption{The observed transcript gain grows with training data, from approximately zero at 3,013 decisions to +3.7 points at 17,126; seed counts also differ across rows. Holdout results: AUROC in \% (per-seed mean $\pm$ s.d.\ where several seeds exist) and the gain of E0 + text over E0 in AUROC points, as a per-seed mean $\pm$ s.d.\ and as the single aggregate named in the cell, with its game-bootstrap 95\% interval.}
\label{tab:scaling}
\fitwidthv{
\begin{tabular}{@{}ccccc@{}}
\toprule
Training decisions & Seeds & Text AUROC & \begin{tabular}[c]{@{}c@{}}E0 + text $-$ E0,\\per-seed mean $\pm$ s.d.\end{tabular} & E0 + text $-$ E0 [95\% CI] \\
\midrule
3,013 & 1 & 66.4 & $-$0.0 & $-$0.0 [$-$0.2, 0.2] (one seed) \\
5,600 & 2 & 71.4$\pm$0.2 & +1.5$\pm$0.3 & +1.7 [0.8, 2.5] (two-seed ensemble) \\
17,126 & 4 & 73.5$\pm$0.9 & +3.3$\pm$0.9 & +3.7 [2.6, 4.9] (four-seed ensemble) \\
\bottomrule
\end{tabular}

}
\end{table}

\paragraph{Seat-reference masking.} Table~\ref{tab:masking} repeats the seed-0 full-train text model with the voter's transcript masked. Every seat reference becomes [N]: the Russian number words one to ten in all cardinal, ordinal and collective forms, their seat nouns and diminutives, the word for ``number'', and glued ASR tokens that contain them. The mask covers 491,395 of 3,264,458 tokens (15.1\%); the context lines (day, ballot, the voter's seat and nomination) and the question are unchanged. A second model also replaces vote and nomination words with [V] (55,358 more tokens). For example (translated from the ASR), ``so we vote for three \dots{} player number three is surely the last black one'' becomes ``so we vote for [N] \dots{} player [N] [N] is surely the last black one''. The mask also hides uses of these number words that do not refer to seats. The loss is largest in speeches that mention voting ($-7.9$ points [$-10.7$, $-5.4$] on 1,063 decisions) and smaller in the others ($-2.9$ [$-5.7$, $-0.2$] on 720). The unmasked seed-0 model showed the same pattern in a post hoc split of its gain over E0 ($+5.5$ [3.6, 7.3] when the speech mentions voting, $+2.1$ [0.3, 3.8] otherwise). Collapsing participant references also destroys coreference between speakers, nominees and mentioned players. The result is consistent with sensitivity to participant references but does not isolate reference grounding from the loss of relational information; no masking was run for the other-player branch.

\begin{table}[h]
\centering
\small
\caption{Removing distinctions between participant references reduces transcript AUROC by 5.9 points and eliminates its stacked gain over E0. Masking also breaks coreference, so this does not isolate a reasoning mechanism. The seed-0 model uses 17,126 training decisions. Top: holdout AUROC in \% with game-bootstrap 95\% intervals; $\Delta$ in AUROC points against the row above, overall and within nominee count, and the gain of the model stacked with E0 over E0. Bottom: holdout split, defined after scoring, by whether the voter's speech contains a word of the Russian voting family; $\Delta$: seats masked minus as transcribed.}
\label{tab:masking}
\fitwidthv{
\begin{tabular}{@{}l@{}}
\begin{tabular}{@{}lcccccc@{}}
\toprule
Voter-speech text model (Qwen3-VL-4B) & Masked tokens, \% & Holdout [95\% CI] & Within count & $\Delta$ vs row above [95\% CI] & $\Delta$ within count & $\Delta$ E0 + model vs E0 \\
\midrule
Voter speech as transcribed (seed 0) & 0 & 74.3 [71.9, 76.8] & 68.2 & -- & -- & +4.1 [3.0, 5.4] \\
Seat references $\rightarrow$ [N] & 15.1 & 68.4 [65.8, 71.0] & 59.2 & $-$5.9 [$-$7.9, $-$4.1] & $-$9.0 [$-$11.9, $-$6.0] & 0.0 [$-$0.3, 0.3] \\
\quad + vote words $\rightarrow$ [V] & 16.7 & 68.3 [65.7, 70.8] & 59.0 & $-$0.1 [$-$0.6, 0.3] & $-$0.2 [$-$1.3, 0.9] & 0.0 [$-$0.3, 0.3] \\
\bottomrule
\end{tabular}\\[8pt]
\begin{tabular}{@{}lccccc@{}}
\toprule
Holdout subset (post hoc) & $n$ & Switch \% & As transcribed & Seats masked & $\Delta$ [95\% CI] \\
\midrule
Speech mentions voting & 1,063 & 50.6 & 75.9 & 68.0 & $-$7.9 [$-$10.7, $-$5.4] \\
No mention of voting & 720 & 47.6 & 71.9 & 69.0 & $-$2.9 [$-$5.7, $-$0.2] \\
\bottomrule
\end{tabular}
\end{tabular}

}
\end{table}

\section{The expanded-context branch}
\label{sec:suppl_others}

\paragraph{Input and training.} The other-player branch receives one prompt per decision. It holds a short description of the rules, the nominations and first votes of earlier days, the seats that no longer speak, today's ordinary speeches in speaking order as ASR text with every nomination placed after its nominator's turn (including the voter's own nomination), the nominations summary and the ballot; the target voter's own speech line is replaced by ``(speech not shown)'', and the question asks about this voter only. Prompts average 2,094 tokens on the training decisions, without truncation. Training follows the recipe of the voter branch (Qwen3-VL-4B, text only, LoRA rank 16, one epoch of 1,070 steps with 16 decisions per step, checkpoint at half or one epoch on the same validation subset), with seeds 0, 1 and 2.

\paragraph{Collapse diagnosis.} A whole-day model can learn to ignore the speeches and reproduce the public record (see below). Each seed's validation scores were therefore correlated with those of a matched day model that receives no speech text; the declared rule calls a seed collapsed at $r \geq 0.95$ and distinct from the no-speech model at $r \leq 0.90$, and it was recorded in the locks of seeds 1 and 2 before their holdout was scored (seed 0 was checked with the same rule afterwards). All three seeds fall below the collapse threshold ($r$ = 0.866, 0.888 and 0.893), and on the holdout each improves on the no-speech model by 4.1 to 4.8 points. This score-correlation diagnostic does not identify which speech information they use.

\paragraph{Results.} Table~\ref{tab:others_seeds} gives each seed and the three-seed ensemble. Added to E0 + the three-seed voter branch, every O seed improves AUROC ($+1.8$ [0.9, 2.7], $+2.3$ [1.2, 3.4] and $+2.0$ [1.2, 2.9] points); the O ensemble gains $+2.2$ [1.2, 3.2], with a $+4.5$ [2.8, 6.1] gain within nominee count. The standalone O--T difference is uncertain ($-0.2$ [$-2.2$, 1.8] points); added to E0 it gains $+3.5$ [2.3, 4.7]. T and O scores correlate 0.86 on the holdout. The validation-fitted stack uses both branches, and its test-set gain shows that their scores provide complementary prediction under this evaluation.

\begin{table}[h]
\centering
\small
\caption{Each of the three O seeds improves the E0 + voter stack; a fourth voter seed and the no-speech branch do not reproduce the gain. O uses Qwen3-VL-4B with one text prompt per decision, excluding the target voter\textquotesingle s speech. Top: AUROC in \% per seed and as a three-seed ensemble; $r$: Pearson correlation of validation scores with the no-speech day model (collapse threshold $r \geq 0.95$); last column: paired holdout gain over the no-speech day model in points. Bottom: paired holdout gains in AUROC points over the named reference with game-bootstrap 95\% intervals, within nominee count, and on validation (five-fold game-grouped cross-fit). E0 + voter: E0 stacked with the three-seed voter branch unless a seed is named. Controls compare against the fourth-seed voter ensemble and the no-speech day model.}
\label{tab:others_seeds}
\fitwidthv{
\begin{tabular}{@{}l@{}}
\begin{tabular}{@{}lccccc@{}}
\toprule
Other players' speeches (Qwen3-VL-4B) & Validation & Holdout [95\% CI] & Within count & \begin{tabular}[c]{@{}c@{}}$r$ with no-speech\\model (validation)\end{tabular} & $-$ no-speech model [95\% CI] \\
\midrule
Seed 0 & 72.2 & 73.2 [70.6, 75.5] & 68.0 & 0.87 & +4.1 [2.2, 6.2] \\
Seed 1 & 73.3 & 73.8 [71.3, 76.3] & 69.2 & 0.89 & +4.8 [2.7, 7.0] \\
Seed 2 & 72.5 & 73.6 [71.1, 75.9] & 68.7 & 0.89 & +4.5 [2.6, 6.6] \\
Three-seed ensemble & 73.0 & 73.9 [71.3, 76.3] & 69.2 & 0.89 & +4.9 [2.9, 7.0] \\
\midrule
No-speech day model (public record only) & 68.2 & 69.0 [66.4, 71.6] & 60.2 & -- & -- \\
\bottomrule
\end{tabular}\\[8pt]
\begin{tabular}{@{}llcccc@{}}
\toprule
Model (holdout) & Reference & AUROC & $\Delta$, points [95\% CI] & Within count & Validation \\
\midrule
E0 + voter + other players, seed 0 & E0 + voter & 76.0 & +1.79 [0.92, 2.69] & +3.80 [2.29, 5.32] & +1.20 \\
E0 + voter + other players, seed 1 & E0 + voter & 76.5 & +2.28 [1.21, 3.39] & +4.47 [2.66, 6.31] & +1.89 \\
E0 + voter + other players, seed 2 & E0 + voter & 76.2 & +2.00 [1.16, 2.86] & +4.07 [2.59, 5.53] & +1.40 \\
Per-seed mean $\pm$ s.d. & E0 + voter & 76.2$\pm$0.2 & +2.02$\pm$0.25 & +4.11$\pm$0.34 & +1.50$\pm$0.36 \\
E0 + voter + other players, three seeds & E0 + voter & 76.4 & +2.18 [1.23, 3.18] & +4.46 [2.81, 6.13] & +1.59 \\
E0 + other players, three seeds & E0 & 74.1 & +3.51 [2.26, 4.74] & +6.26 [4.08, 8.38] & +2.71 \\
\midrule
\multicolumn{6}{@{}l}{\emph{Controls}} \\
E0 + voter, fourth voter-only seed added & E0 + voter & 74.3 & +0.05 [$-$0.06, 0.16] & +0.04 [$-$0.17, 0.25] & $-$0.01 \\
E0 + voter (seed 0) + no-speech day model & E0 + voter (seed 0) & 74.7 & +0.01 [$-$0.07, 0.08] & $-$0.03 [$-$0.18, 0.09] & $-$0.02 \\
E0 + voter + no-speech day model & E0 + voter & 74.3 & +0.06 [$-$0.12, 0.24] & $-$0.15 [$-$0.47, 0.15] & +0.06 \\
E0 + voter + other players & E0 + voter + no-speech & 76.4 & +2.12 [1.15, 3.13] & +4.62 [2.96, 6.35] & +1.53 \\
\bottomrule
\end{tabular}
\end{tabular}

}
\end{table}

\paragraph{Controls.} The voter branch of the base averages three seeds; a fourth voter seed moves E0 + voter from 0.7422 to 0.7427 (+0.05 AUROC points), compared with the +2.2-point O-branch gain. This makes a simple seed-count explanation unlikely, although the control does not fully match model diversity. The no-speech day model receives the same earlier-day record, speaking order, nominations and ballot as text, with all speech removed. It reaches 0.690 [0.664, 0.716], with a difference from E0 of $-1.5$ points [$-3.0$, $-0.1$], and adds 0.0 points [-0.1, 0.1] to E0 + seed-0 voter; its effect on the three-seed base is also uncertain (+0.06 [-0.12, 0.24]). This control does not reproduce the observed O-branch gain and is consistent with added information in the speeches, without identifying which speech content drives it.

\paragraph{Whole-day single-sequence model.} An earlier design, scored on the same holdout before the other-player branch was designed, reads the whole day, including the voter's own speech, as one sequence per game day with an answer slot for every nominator. It is unstable across seeds (Table~\ref{tab:wholeday}): seeds 0 to 3 reach 0.741, 0.695, 0.697 and 0.749. Seeds 1 and 2 collapsed to the no-speech solution; their validation scores correlate 0.97 with the no-speech model, and the validation subset showed the collapse when the checkpoint was selected. This is why the main paper decomposes the day into a voter branch and a per-decision other-player branch, which did not collapse at any seed.

\begin{table}[h]
\centering
\small
\caption{Two of four whole-day model seeds collapse to the no-speech solution, exposing instability hidden by a single aggregate score. Each sequence contains the full day, including the voter\textquotesingle s speech. Values are holdout AUROC in \% and validation correlation with the no-speech model.}
\label{tab:wholeday}
\fitwidthv{
\begin{tabular}{@{}lccccc@{}}
\toprule
Whole-day sequence (voter speech included) & Validation & Holdout [95\% CI] & Within count & \begin{tabular}[c]{@{}c@{}}$r$ with no-speech\\model (validation)\end{tabular} & $-$ no-speech model [95\% CI] \\
\midrule
Seed 0 & 74.3 & 74.1 [71.6, 76.6] & 69.0 & 0.86 & +5.1 [2.9, 7.5] \\
Seed 1 & 69.7 & 69.5 [66.9, 72.1] & 61.3 & 0.97 & +0.5 [$-$0.3, 1.4] \\
Seed 2 & 69.3 & 69.7 [67.1, 72.2] & 61.6 & 0.97 & +0.7 [$-$0.0, 1.4] \\
Seed 3 & 75.3 & 74.9 [72.4, 77.4] & 70.1 & 0.82 & +5.9 [3.6, 8.3] \\
\midrule
No-speech day model & 68.2 & 69.0 [66.4, 71.6] & 60.2 & -- & -- \\
\bottomrule
\end{tabular}

}
\end{table}

\section{Target-account robustness protocol}
\label{sec:suppl_ta}

The protocol of Sec.~\ref{sec:splits} trains on 3,013 decisions instead of 17,126 and tests on 3,643 decisions of 382 development test games whose labels were inspected during development. Table~\ref{tab:ta} gives its rows. E0 combines public events with 13 ASR-derived seat-mention counts and reaches 0.698. The two-seed fine-tuned voter branch reaches 0.694 from text and 0.704 from frames + text, and stacked with E0 its text model reaches 0.704. The language gains are small here, consistent with the small training set: on the holdout protocol, the same recipe trained on 3,013 decisions adds nothing to E0 either (Table~\ref{tab:scaling}). The fine-tuned voter text adds little here, and the other-player branch was not run under this protocol, so it does not test replication of the interaction result.

\begin{table}[h]
\centering
\small
\caption{Refitting without target accounts leaves a smaller, seed-sensitive transcript gain. Because the training pool also shrinks, this comparison cannot attribute the change solely to account exclusion. Protocol: models trained without the 957 target accounts (3,013 training and 661 validation decisions) and tested on 3,643 decisions of 382 development test games whose labels were read during development. Top: AUROC in \% with game-bootstrap 95\% intervals and within nominee count; fine-tuned rows are two-seed ensembles, with seed 0 / seed 1 alone in the second column; frozen speech embeddings: mean $\pm$ s.d.\ over three seeds. Bottom: paired differences in AUROC points; the last row repeats the holdout protocol with the same number of training decisions.}
\label{tab:ta}
\fitwidthv{
\begin{tabular}{@{}l@{}}
\begin{tabular}{@{}lccc@{}}
\toprule
Target-account robustness protocol (test: 3,643 decisions) & Seed 0 / seed 1 & \begin{tabular}[c]{@{}c@{}}AUROC [95\% CI]\\(VLM: two-seed ensemble)\end{tabular} & Within count \\
\midrule
Structure & -- & 66.0 [64.2, 67.9] & 51.0 \\
\quad + mentions & -- & 68.4 [66.7, 70.2] & 58.5 \\
Public events + ASR mentions (E0) & -- & 69.8 [68.1, 71.6] & 61.2 \\
Frozen speech embeddings (transformer, text) & -- & 68.3$\pm$1.2 & -- \\
Qwen3-32B, zero-shot, day transcript & -- & 56.6 & -- \\
\midrule
\multicolumn{4}{@{}l}{\emph{Fine-tuned Qwen3-VL-4B, voter's speech (3,013 TA training decisions)}} \\
Text & 66.6 / 70.6 & 69.4 [67.8, 71.1] & 60.6 \\
Frames + text & 69.1 / 71.0 & 70.4 [68.8, 72.1] & 62.0 \\
E0 + text & 69.9 / 71.0 & 70.4 [68.7, 72.1] & 62.2 \\
E0 + frames + text & 70.7 / 71.0 & 71.0 [69.4, 72.7] & 63.4 \\
\bottomrule
\end{tabular}\\[8pt]
\begin{tabular}{@{}lccc@{}}
\toprule
Target-account, AUROC points & Seed 0 & Seed 1 & Two-seed ensemble \\
\midrule
E0 + text $-$ E0 & +0.1 [$-$0.1, 0.2] & +1.2 [0.8, 1.5] & +0.6 [0.3, 0.8] \\
Frames $-$ text & +2.5 [1.6, 3.5] & +0.4 [$-$0.3, 1.1] & +1.0 [0.4, 1.7] \\
E0 + frames + text $-$ E0 + text & +0.8 [0.3, 1.2] & $-$0.1 [$-$0.2, 0.1] & +0.6 [0.4, 0.8] \\
\midrule
Holdout protocol, 3,013 training decisions: E0 + text $-$ E0 & $-$0.0 [$-$0.2, 0.2] & -- & -- \\
\bottomrule
\end{tabular}
\end{tabular}

}
\end{table}

\section{Historical diagnostics: public actions and frozen speech}
\label{sec:primary_extra}

\begin{table}[h]
\centering
\small
\caption{Target speech and the expanded branch improve on the original logistic E0 baseline; added frames do not establish a further gain. Results use 1,783 historical holdout decisions. AUROC and within-count AUROC are in percent; differences are in percentage points. This table retains the checkpoint-selected voter branch and the original frozen baselines. The separate fixed-one-epoch V0--V7 audit uses its own matched controls.}
\label{tab:historical_ladder}
\fitwidth{
\begin{tabular}{@{}lccc@{}}
\toprule
Model & Holdout AUROC [95\% CI] & Within nominee count & $\Delta$ [95\% CI] \\
\midrule
Structure & 66.8 [64.1, 69.3] & 54.7 &  \\
\quad + mentions & 69.0 [66.4, 71.6] & 60.3 &  \\
Public events + ASR mentions (E0) & 70.5 [68.0, 73.2] & 63.2 &  \\
Frozen speech embeddings (transformer, text) & 70.0$\pm$1.0 & 62.8$\pm$1.8 &  \\
\midrule
Fine-tuned VLM, target voter's speech & 74.1 [71.6, 76.6] & 67.8 &  \\
\quad + frames & 74.5 [72.0, 76.9] & 68.3 & +0.4 [$-$0.1, 0.9] \\
E0 + target voter's speech & 74.2 [71.7, 76.8] & 68.5 & +3.7 [2.6, 4.8] \\
\midrule
Fine-tuned VLM, other players' speeches & 73.9 [71.3, 76.3] & 69.2 &  \\
\textbf{E0 + target voter's speech + other players' speeches} & \textbf{76.4} [73.9, 78.9] & \textbf{72.9} & \textbf{+2.2} [1.2, 3.2] \\
\bottomrule
\end{tabular}

}
\end{table}

\paragraph{Selection and reproducibility.} The linear ladder chose regularization from $\{0.001, 0.01, 0.1, 1\}$ and the number of speech-embedding principal components (64 or 128, fitted on training days only) on validation. The transformer grid covered width, depth, dropout and learning rate (176 runs, seed 42, validation only). Each evaluation configuration has a lock file with SHA-256 hashes of its code, inputs and configuration list. Reconstructed predictors reproduce the stored original scores (0.6901 and 0.7009; gain $+0.0108$ [0.0002, 0.0213]); these are estimates on the historical benchmark partition described in Sec.~\ref{sec:splits}.

\paragraph{Interpretable interaction model.} The model of the original frozen evaluation (\emph{interaction}) adds to structure and mention counts the same counts split into speeches before and after the voter's own turn and ten indicators of explicit vote-commitment phrases. On the holdout, mention counts add 2.2 AUROC points [1.0, 3.6] to structure, and the interaction model adds 1.1 more [0.0, 2.1] and reaches 0.701.

\paragraph{Speaker-aware transformer.} Each ordinary speech of the day is a token. A token sums linear projections of its E5 text, ImageBind audio and ImageBind video embeddings~\cite{girdhar2023imagebind} and of its duration and length, a learned embedding of six speaker relations to the decision (the voter, the voter's nominee, another nominee, the player who nominated the voter today, another nominator, other), learned embeddings of the absolute turn and of the offset from the voter's turn, and optional events (the speaker's earlier-day nominations, votes and exits, and earlier-day nominations and votes between the speaker and the voter or nominee). A pre-norm transformer encoder reads the day with a class token; the class token, the voter token and the mean token are joined with the order-free structure block in an MLP with a linear skip on the structure block. Width (128/256), depth (2/4), dropout and learning rate are chosen on validation with seed 42 (AdamW, early stopping on validation AUROC); the locked configuration is trained with seeds 42, 43 and 44. We report the mean and s.d. of the per-seed AUROC, and paired differences on the seed-averaged logit. On the holdout, text tokens reach 0.700 $\pm$ 0.010, audio tokens 0.687 $\pm$ 0.009, video tokens 0.701 $\pm$ 0.003 and text + audio + video tokens 0.699 $\pm$ 0.004. Over text tokens the transformer reaches the level of the interaction model (difference of the seed ensemble $+0.3$ [$-1.3$, 2.0]). Speech media do not add to text: audio and video tokens change the transformer by $+0.3$ [$-0.8$, 1.3] on the holdout and $+0.1$ [$-0.9$, 1.0] under the target-account robustness protocol, where audio-only and video-only tokens fall 3 points below text.

\paragraph{Order ablation.} A day's speaking order is a rotation of seats, so every row of Table~\ref{tab:order} hides seat identities and speech positions. The day's other speeches matter: an unordered bag of all speeches improves on the voter's own speech by 1.5 points [0.5, 2.5]. Explicit order adds no detectable gain on the holdout. In the linear model, splitting the speeches at the voter's turn in the true order scores 0.9 points [$-2.0$, 0.1] below the ensemble of three shuffled-order models, and the transformer gains 0.5 [$-0.7$, 1.8] from true over shuffled positions; under the target-account robustness protocol the transformer gains 1.0 [0.2, 1.9]. The largest single source among the linear models is public action: the day's nominations and the public record of earlier days, without speech embeddings, reach 0.705, 2.3 points [1.0, 3.7] above order-free structure + mentions. Frozen E5 embeddings of the day's speeches, pooled as in the order ablation, add nothing on top of public action ($-0.5$ [$-1.9$, 1.0]).

\begin{table}[h]
\centering
\small
\caption{True speech order does not consistently beat shuffled order across the linear and transformer comparisons. AUROC is in \%. Every row uses the order-free structure block, without seat identities or speech positions. Linear rows are single fits, except shuffled order (mean $\pm$ s.d. over three shuffles); transformer rows are mean $\pm$ s.d. over three seeds. Paired differences in the text use averaged prediction scores, so they need not equal differences between the displayed mean AUROCs. Target-acc.: target-account robustness protocol.}
\label{tab:order}
\fitwidthv{
\begin{tabular}{@{}lcc@{}}
\toprule
Input & Holdout & Target-acc. \\
\midrule
\multicolumn{3}{@{}l}{\emph{Linear, order-free structure block}} \\
Order-free structure + mentions & 68.2 & 68.7 \\
\quad + target speech only & 67.9 & 68.7 \\
\quad + all speeches, unordered & 69.4 & 69.1 \\
\quad + speaker relations & 68.3 & 69.2 \\
\quad + true order & 69.3 & 68.2 \\
\quad + shuffled order & 69.8$\pm$0.2 & 67.9$\pm$0.3 \\
\quad + true order + events & 70.1 & 68.7 \\
E0: public events + ASR mentions & 70.5 & 69.8 \\
\midrule
\multicolumn{3}{@{}l}{\emph{Speaker-aware transformer, text}} \\
Bag of speeches & 68.4$\pm$0.8 & 68.1$\pm$0.7 \\
Shuffled order + speakers & 68.7$\pm$0.5 & 68.1$\pm$1.2 \\
True order + speakers & 69.1$\pm$0.6 & 69.3$\pm$0.3 \\
\quad + events & 70.0$\pm$1.0 & 68.3$\pm$1.2 \\
\bottomrule
\end{tabular}

}
\end{table}

\paragraph{What the order ablation tests.} The ablation removes explicit order: seat identities, speech positions and the order-carrying controls. Some order information remains in the content. On validation, the order-free structure block predicts whether the voter's nominee spoke before the voter with AUROC 0.62, and E5 embeddings predict a speech's relative position with Spearman correlation 0.24 and the speaking seat with 15\% accuracy (10\% by chance). The ablation therefore tests explicit order encoding, not every trace of order.

\paragraph{Further rows.} Averaging the logits of the three seeds acts as an ensemble and raises AUROC by 0.3 to 0.8 points on the holdout and by up to 2 points under the target-account robustness protocol, which also trains on 5.7 times fewer decisions; the tables therefore report per-seed means. Adding pooled EmotiEff face and GigaAM emotion features to the text, audio and video tokens lowers AUROC ($-0.6$ [$-1.5$, 0.3] on the holdout, $-2.4$ [$-3.4$, $-1.4$] under the target-account robustness protocol). A transformer trained as a residual on the interpretable interaction model reaches 0.713, $+1.2$ [0.3, 2.1] over that model; this is a sensitivity analysis on the historical holdout. On the development test games, the text transformer reaches 0.718 against 0.715 for the interpretable interaction model.

\section{Webcam frames across settings}
\label{sec:suppl_frames}

Table~\ref{tab:frames_settings} collects the checkpoint-selected comparisons of fine-tuned models with and without frames; the later fixed-epoch audit is reported separately in Sec.~\ref{sec:suppl_video_e2e}. With the voter branch at full training size, four seeds give $+0.3$ [$-0.1$, 0.7]. Qwen3-VL-8B with the same recipe and one seed gives $-0.4$ [$-1.1$, 0.2]; its text model reaches 0.748 and its frames model 0.744, and the 8B text model is $+0.5$ [$-0.4$, 1.4] above the seed-0 4B text model. With 3,013 training decisions the difference is $-0.8$ [$-1.8$, 0.2], and for hidden-role inference from one speech it is $-1.3$ [$-2.3$, $-0.2$]. Under the target-account robustness protocol, seed 0 gave $+2.5$, alongside a weak seed-0 text model: that model adds only $+0.1$ to E0, against $+1.2$ for seed 1. At seed 1 the difference is $+0.4$ [$-0.3$, 1.1], and the two-seed ensemble, which still contains the weak seed-0 text model, gives $+1.0$ [0.4, 1.7]; stacked with E0 the two-seed difference is $+0.6$ [0.4, 0.8], with a larger difference in seed 0 ($+0.8$ [0.3, 1.2]; seed 1: $-0.1$ [$-0.2$, 0.1]). The reduced-training target-account ensemble has a positive frame gain, but the effect is seed-sensitive and does not recur consistently across the other settings.

\begin{table}[h]
\centering
\small
\caption{Frame gains vary across training sizes and tasks; the positive reduced-data target-account result does not recur consistently in the other settings. Frames + text minus the matched text-only model: holdout difference in AUROC points with game-bootstrap 95\% intervals, and the same difference on validation, by number of training examples (decisions; speeches for the hidden-role row). $^*$Target-account robustness protocol: test on its 3,643 decisions, validation on its 661. $^\dagger$Hidden-role inference from one speech: 5,701 holdout speeches.}
\label{tab:frames_settings}
\fitwidthv{
\begin{tabular}{@{}lcccc@{}}
\toprule
Setting & Training examples & Seeds & Frames $-$ text [95\% CI] & Validation $\Delta$ \\
\midrule
Voter's speech, Qwen3-VL-4B & 17,126 & four-seed ens. & +0.3 [$-$0.1, 0.7] & 0.0 \\
 & 17,126 & three-seed ens. & +0.4 [$-$0.1, 0.9] & $-$0.1 \\
 & 5,600 & two-seed ens. & $-$0.1 [$-$0.7, 0.5] & $-$0.1 \\
 & 5,600 & seed 0 & $-$0.3 [$-$1.1, 0.4] & +0.4 \\
 & 3,013 & seed 0 & $-$0.8 [$-$1.8, 0.2] & $-$1.3 \\
Voter's speech, Qwen3-VL-8B & 17,126 & seed 0 & $-$0.4 [$-$1.1, 0.2] & $-$0.0 \\
Target-account robustness protocol$^*$, 4B & 3,013 & seed 0 & +2.5 [1.6, 3.5] & +3.6 \\
 & 3,013 & seed 1 & +0.4 [$-$0.3, 1.1] & $-$0.2 \\
 & 3,013 & two-seed ens. & +1.0 [0.4, 1.7] & +1.2 \\
Hidden role (one speech)$^\dagger$, 4B & 17,126 & seed 0 & $-$1.3 [$-$2.3, $-$0.2] & $-$1.9 \\
\bottomrule
\end{tabular}

}
\end{table}

\section{Controlled visual adaptation and frame-budget audit}
\label{sec:suppl_video_e2e}

This audit asks whether the small contribution of speaker-side video to action forecasting is explained by freezing the visual encoder, sampling too few frames, or a low per-frame pixel budget. Table~\ref{tab:video_e2e_audit} reports the fixed V0--V7 experiments and their matched controls on both evaluation cohorts. These experiment IDs are local to this audit and are distinct from the prompt variants in the earlier zero-shot experiments.

\begin{table*}[t]
\centering
\small
\caption{Changing frame count, visual adaptation and resolution does not establish a repeatable gain beyond transcript input. The audit uses the historical holdout (1,783 decisions, 189 games) and game-disjoint replication (4,544 decisions, 398 games). AUROC is the three-seed ensemble score, not the mean seed AUROC. $\Delta$ is the paired difference from the named reference in AUROC points, with a 95\% game-bootstrap interval. All predictive rows receive public context; transcript and frame inputs are from the target voter's own speech. No E0 stack is added. $T_{\mathrm{audit}}$ is the fixed-epoch transcript control, distinct from checkpoint-selected T in the primary comparison. ``Visual LoRA'' denotes adapter tuning, not full-parameter fine-tuning. V0 is a technical check and provides no predictive AUROC. Face-crop inputs are not part of this audit; they are evaluated separately as frozen representations in Sec. ~\ref{sec:suppl_video}.}  
\label{tab:video_e2e_audit}
\resizebox{\textwidth}{!}{%
\begin{tabular}{lllcccc}
\toprule
 & & & \multicolumn{2}{c}{Historical holdout} & \multicolumn{2}{c}{Game-disjoint replication} \\
\cmidrule(lr){4-5}\cmidrule(lr){6-7}
ID & Configuration & Reference & AUROC & $\Delta$ [95\% CI], points & AUROC & $\Delta$ [95\% CI], points \\
\midrule
$T_{\mathrm{audit}}$ & Transcript only & -- & 0.7469 & -- & 0.7245 & -- \\
V0 & Gradient flow and adapter reload, 8/32 frames & -- & \multicolumn{4}{c}{Passed; technical check, no predictive AUROC} \\
V1 & Transcript + 8 frames; frozen vision & $T_{\mathrm{audit}}$ & 0.7468 & $-0.01$ [$-0.45$, $+0.43$] & 0.7239 & $-0.07$ [$-0.34$, $+0.18$] \\
V2 & Transcript + 8 frames; visual LoRA & $T_{\mathrm{audit}}$ & 0.7475 & $+0.06$ [$-0.42$, $+0.53$] & 0.7245 & $+0.00$ [$-0.26$, $+0.25$] \\
V3 & Transcript + 32 frames; frozen vision & $T_{\mathrm{audit}}$ & 0.7457 & $-0.12$ [$-0.57$, $+0.33$] & 0.7240 & $-0.06$ [$-0.32$, $+0.23$] \\
V4 & Transcript + 32 frames; visual LoRA & $T_{\mathrm{audit}}$ & 0.7464 & $-0.05$ [$-0.54$, $+0.41$] & 0.7251 & $+0.06$ [$-0.24$, $+0.37$] \\
V5 frozen & Visual tower + temporal head; frozen & -- & 0.6689 & -- & 0.6533 & -- \\
V5 adapted & Visual tower + temporal head; visual LoRA & V5 frozen & 0.6691 & $+0.025$ [$-0.013$, $+0.065$] & 0.6537 & $+0.039$ [$+0.004$, $+0.078$] \\
V6 C & Public context only & -- & 0.6836 & -- & 0.6698 & -- \\
V6 F & Public context + 32 frames; no transcript & V6 C & 0.6810 & $-0.26$ [$-0.56$, $+0.01$] & 0.6708 & $+0.10$ [$-0.10$, $+0.30$] \\
V7 full & Transcript + 32 frames; higher resolution & V3 & 0.7465 & $+0.08$ [$-0.26$, $+0.41$] & 0.7243 & $+0.04$ [$-0.19$, $+0.26$] \\

\bottomrule
\end{tabular}%
}
\end{table*}

\paragraph{Training and evaluation.} All predictive configurations use the same 17,126 training decisions, seeds 0, 1 and 2, an effective batch size of 16, and a fixed one-epoch checkpoint. Qwen3-VL-4B supplies the language and visual components. The shared public context specifies the day, ballot candidates, voter seat and the voter's nomination; it contains no observed current vote. V1--V4 and V7 full also receive the ASR transcript. Each seed's logits are standardized using its scores on the pre-existing 1,000-decision validation-selection subset, and the standardized logits are averaged with equal weights. Neither these normalization parameters nor ensemble weights are fitted to test labels. Architecture selection for the dependent V6/V7 experiments uses the mean validation-selection AUROC over the three seeds of V1--V4; it selects V3 (32 frames, frozen visual tower), before using test outcomes for this summary. The replication cohort is disjoint by game ID, historical rather than prospective, and not established to be account- or person-disjoint.

\paragraph{V0--V4: gradient flow, adaptation and frame count.} V0 verifies nonzero gradients in the language, visual and merger components for 8 and 32 frames, and exact score agreement after saving and reloading an adapter on the checked example. It is not a predictive benchmark. V1 reconstructs the earlier 8-frame frozen-vision baseline by training three new adapters, since the earlier adapters were not retained. V2 adds rank-16 LoRA to the visual blocks and merger as well as the language model. V3 and V4 repeat the frozen/adapted comparison with 32 uniformly sampled frames. The low per-frame budget is 57,600 pixels. Nonzero visual and merger gradients are also recorded in the predictive V2/V4 training runs. Thus the absence of a stable gain cannot be attributed to a disconnected visual training path in these runs. Compared with the matched transcript-only control $T_{\mathrm{audit}}$, every V1--V4 interval includes zero on both cohorts. For V4, the difference is $-0.05$ [$-0.54$, $+0.41$] points on the historical holdout and $+0.06$ [$-0.24$, $+0.37$] on replication.

\paragraph{V5: a visual tower with a temporal head.} This pair removes the language decoder and transcript. A two-layer temporal transformer pools the Qwen visual tower's frame features and predicts the action jointly with public context. The frozen variant trains the head only; the adapted variant additionally applies LoRA to the last four visual blocks and the merger. This is a Qwen visual-tower experiment, not a V-JEPA fine-tuning result. Adaptation changes AUROC by $+0.025$ [$-0.013$, $+0.065$] points on the historical holdout and $+0.039$ [$+0.004$, $+0.078$] on replication. The latter interval is above zero before any correction for multiple comparisons, but the effect is very small and the historical interval includes zero. Without an otherwise identical context-only temporal-head control, the absolute V5 AUROC does not isolate information from video.

\paragraph{V6: video without the transcript.} We compare the selected 32-frame Qwen configuration without the transcript (F) with a separately trained public-context-only control (C). Adding frames changes AUROC by $-0.26$ [$-0.56$, $+0.01$] points on the historical holdout and $+0.10$ [$-0.10$, $+0.30$] on replication. Neither interval excludes zero. The AUROC above chance for F therefore should not be interpreted as evidence that video alone predicts switches: both F and C receive public context.

\paragraph{V7: per-frame pixel budget.} The full-frame comparison raises the per-frame cap from 57,600 to 262,144 pixels while retaining the selected 32-frame frozen-vision configuration. Images are not enlarged beyond source detail. Relative to V3, this changes AUROC by $+0.08$ [$-0.26$, $+0.41$] points on the historical holdout and $+0.04$ [$-0.19$, $+0.26$] on replication. This audit uses full frames only. Face-crop representations are evaluated separately in Sec. \ref{sec:suppl_video}; a matched full-frame versus face-crop comparison under visual adaptation is outside its scope.

\paragraph{Media handling and uncertainty.} Frames are decoded from raw clips on demand. The decoder logs invalid packets and samples valid decoded frames; for short clips it uses the observed time span. Missing or undecodable video is retained as an example without frame input in the Qwen conditions, and as a zero visual-feature fallback in V5. These policies limit the interpretation to the implemented pipelines rather than ideal complete media. The descriptive analysis uses 2,000 paired bootstrap replicates, resampling complete games with seed 20261018. Intervals condition on the three fitted models and do not include retraining uncertainty or a correction for the family of comparisons. All configurations were fixed before scoring, and no test-based model selection was performed in this analysis. The historical holdout has also been inspected in earlier experiments.

\paragraph{Interpretation.} In the tested configurations, increasing the frame count, adapting the visual tower with LoRA, and increasing the pixel budget do not produce a stable incremental gain over the matched transcript control or lower-resolution configuration across the two cohorts. The small V5 adaptation effect does not change that conclusion. These results concern the current speaker's webcam stream, full-frame inputs and the specified training budget; they do not establish that visual behavior is uninformative in general, and do not address face-crop inputs under adaptation or unseen listener reactions.


\section{Visual-stream audit}
\label{sec:suppl_video}

This section documents the recording conditions and visual representations evaluated for action forecasting and the supplementary role-claim diagnostic. The visual inputs on the latter are summarized in Table~\ref{tab:video_inputs}.

\paragraph{Recordings.} The audited claim clips are WebRTC VP8 webcam feeds. Their usual video bitrate is about 126\,kbit/s (5th to 95th percentile 104 to 134) across resolutions from 320$\times$180 to 1280$\times$720; a small high-bitrate subset is described below. Higher decoded resolution does not guarantee additional recoverable behavioral detail under these compression conditions: 78\% of the claim clips receive less than 0.05 bits per pixel per frame. Among the claim clips, 23\% run below 15 frames per second and 48\% below 25, 27\% change resolution within the clip, the median face is 111 pixels wide, and a third of the face crops are strongly blurred (variance of the Laplacian below 50). 45\% of the claim windows meet a basic requirement for facial action-unit analysis (face at least 64 pixels wide, at least 15 frames per second, no strong blur, face found in at least 80\% of frames), and 21\% a requirement for micro-expressions (face at least 100 pixels wide, at least 25 frames per second, no gap longer than 0.1\,s). Quality is a property of the player's setup: the account explains 36\% of the variance of the quality measures, the game about 10\%.

\paragraph{The pipeline sees the face.} Positive controls on train and validation clips pass. Mouth opening follows the loudness of the same clip (median within-clip correlation 0.11, against 0.00 for time-shifted audio, with the peak at a lag of one frame). In windows with laughter detected from the audio, EmotiEff happiness~\cite{savchenko2025emotieff} rises by 0.8 standard deviations over speech windows of the same clip ($p=7\cdot10^{-12}$), and two independent face models, the MediaPipe smile and EmotiEff happiness, agree within clips ($r=0.44$ over 377,000 frames).

\begin{table}[h]
\centering
\small
\caption{The text role probe contributes to claim-consistency prediction; the tested visual additions show small or uncertain incremental changes. Leave-one-out change of game-grouped cross-validated AUROC, in points, in a fusion with structure, the text role probe and voice, on the 1,504 train and validation claims, with game-bootstrap 95\% intervals. $^\dagger$Uses the speeches after the claim on the same day.}
\label{tab:video_inputs}

\begin{tabular}{@{}lcc@{}}
\toprule
Input & $\Delta$AUROC & 95\% interval \\
\midrule
\multicolumn{3}{@{}l}{\emph{Inputs of the paper's fusion}} \\
Text role probe & +2.9 & [1.5, 4.3] \\
Voice, claim window & +0.5 & [$-$0.1, 1.1] \\
Face, EmotiEff, claim window & +0.5 & [$-$0.1, 1.2] \\
\midrule
\multicolumn{3}{@{}l}{\emph{Other visual inputs}} \\
Action units, blinks, gaze, head pose & $-$0.1 & [$-$0.3, 0.0] \\
Body, hands and self-touch & 0.0 & [$-$0.3, 0.2] \\
Lip movement against speech loudness & 0.0 & [$-$0.1, 0.1] \\
Pulse from skin color & $-$0.1 & [$-$0.2, 0.1] \\
Behavior questions to Qwen3-VL-32B & $-$0.1 & [$-$0.2, 0.0] \\
Visual role probe, 68,419 speeches & $-$0.1 & [$-$0.3, 0.2] \\
Face lie detectors from DOLOS, RLT, MU3D & 0.0 & [0.0, 0.0] \\
Faces of the next speakers$^\dagger$ & +0.1 & [$-$0.1, 0.3] \\
\bottomrule
\end{tabular}


\end{table}

\paragraph{Visual inputs tried.} Table~\ref{tab:video_inputs} lists the visual inputs tested on the 1,504 train and validation claims. They cover facial action units, blinks, gaze and head pose from LibreFace~\cite{chang2024libreface} at the native frame rate (0.9 million frames); body and hand keypoints with self-touch; the coupling of lip movement to speech loudness; the pulse from skin color; fifteen yes/no behavior questions answered by a vision-language model (Qwen3-VL-32B) on frames around the claim; a four-role visual probe trained on 68,419 non-claim speeches in the same way as the text role probe; face models trained on DOLOS~\cite{guo2023audio}, Real-Life Trial~\cite{perez2015deception} and MU3D~\cite{lloyd2019miami}; and the faces of players who speak after the claim. Most variants change AUROC by at most 0.1 point. Asked directly whether the speaker appears to be lying, the vision-language model reaches AUROC 0.484. The best tested variant, facial-expression dynamics with a low-dimensional face projection, adds 0.8 points; the same dynamics with a random projection add 0.6.

\paragraph{Quality checks for the face probe.} A face probe of hidden faction, trained on EmotiEff features from 68,419 ordinary speeches in train and validation games and evaluated on held-out games, reaches AUROC 0.521, 0.513, 0.517, 0.524 and 0.517 across quintiles of a label-free quality index (resolution, frame rate, face size, detection rate). The interaction of quality and score is not significant ($p=0.48$), and the text probe is similarly flat (0.569 to 0.583). About 1\% of clips come from players whose client streams 1280$\times$720 at about 1.3\,Mbit/s. On 735 such clips of 58 accounts the face probe reaches 0.540, and 0.541 on ordinary clips from the same accounts. On the role-claim track, the face model's gain over structure is similar across claim types in the lowest, middle and highest quality thirds (4.1, 3.3 and 3.2 points). These analyses suggest that measured quality strata do not explain the hidden-faction face-probe results; they do not test quality effects on action forecasting or exclude effects on subtle visual behavior. The pulse signal exceeds a background-patch control in 10.5\% of claim windows (5\% expected by chance); a synthetic pulse of 1\% amplitude added to our clips is recovered in 89\% without re-encoding, 72\% after VP8 at 1\,Mbit/s and 30\% at 120\,kbit/s, in line with~\cite{mcduff2017impact}.

\begin{table}[h]
\centering
\small
\caption{The automatic face pipeline has limited discrimination even on original external videos, so re-encoding alone does not explain its low scores. Face-only deception AUROC is in \% (mean $\pm$ s.d. over three seeds, subject-disjoint five-fold cross-validation) with the face pipeline of Mafia-MD, on the original video and after VP8 re-encoding. The counts are the evaluation clips and identity groups, not full-source corpus totals.}
\label{tab:video_ladder}

\begin{tabular}{@{}lccccc@{}}
\toprule
Dataset & Eval. clips / identity groups & Original & 1\,Mbit/s & 270p, 30\,fps & 180p, 15\,fps \\
\midrule
DOLOS & 882 / 111 & 50.0 $\pm$ 1.4 & 48.6 $\pm$ 1.3 & 50.1 $\pm$ 2.5 & 49.8 $\pm$ 0.5 \\
Real-Life Trial & 121 / 32 & 51.4 $\pm$ 2.9 & 58.4 $\pm$ 5.1 & 56.7 $\pm$ 0.5 & 50.4 $\pm$ 4.2 \\
MU3D & 320 / 80 & 51.1 $\pm$ 1.0 & 52.0 $\pm$ 1.0 & 52.1 $\pm$ 0.6 & 50.0 $\pm$ 0.9 \\
\bottomrule
\end{tabular}


\end{table}

Table~\ref{tab:related_datasets_full} reports source-corpus clip totals. This audit uses samples with available videos, labels and face features: all 121 Real-Life Trial clips, grouped into 32 identities by parsing role/trial names in the dataset README; 320 MU3D clips, grouped into 80 identities after normalizing zero-padded filename IDs (the raw prefixes contain 82 spellings); and 882 of the 1,675 DOLOS clips, covering 111 of the 213 source participants because only this subset has the required local media, labels and features. The RLT source has 121 videos; we report the README-derived identity count used for subject-disjoint folds rather than the 56 speaker count found in some summaries.

\paragraph{Other datasets.} Table~\ref{tab:video_ladder} applies the same face pipeline (RetinaFace crops, EmotiEff at 5 frames per second, logistic model on clip statistics) to DOLOS, Real-Life Trial and MU3D at their original quality and after re-encoding. Video-only AUROC lies between 0.48 and 0.59 at every level, already on the original video. The features themselves survive the re-encoding: at 180p and 15 frames per second the median per-frame cosine to the original features is 0.92 to 0.95 and faces are found in at least 97\% of frames; they break down only at 90p. Stronger visual models on DOLOS (frozen DINOv2, CLIP and a face ViT with a temporal head, and a fine-tuned face ViT) stay between 0.47 and 0.54, below voice (0.56), and removing the visual model from a fusion with voice and text raises AUROC by 2.6 points. The visual signal does exist in Real-Life Trial when people code the behavior. The 39 annotated gestures and facial displays of the dataset reach AUROC 0.685 on their own, and the facial displays alone 0.679. In a fusion with voice and text, with recording-condition covariates in every model, they give the largest leave-one-out gain: 9.2 points, against 5.9 for voice and $-2.6$ for text. Automatic inputs do not recover this signal. Video statistics, a model that predicts the 39 codes from video, and the same 39 codes answered by Qwen3-VL-32B all lower the fusion by 3 to 5 points, while voice adds 12. The annotated codes are recovered with a mean AUROC of 0.57 from face and body statistics and 0.63 from the vision-language model, with head movements at chance.

\paragraph{Modern video encoders on the primary task.} Table~\mainref{tab:visual} of the main paper evaluates newer representations on the primary task. V-JEPA 2.1~\cite{assran2025vjepa2,murlabadia2026vjepa21} (the released ViT-L checkpoint distilled from ViT-G) reads 256-pixel face crops in up to four windows of 16 frames at 4 frames per second, centered on equal parts of the first 64\,s of the speech; tubelets of two frames give eight temporal tokens of 0.5\,s per window, and we keep the spatial mean of layers 12, 18 and 24 of 24. PE-Core-L14-336~\cite{bolya2025perception} reads 336-pixel face crops at up to 16 evenly spaced frames of the first 64\,s, and two whole frames; we keep the class token and the patch mean of layers 6, 12, 18 and 24 and the attention-pooled output embedding. Clip features are means over time, and within-speech dynamics are mean absolute differences between consecutive V-JEPA tokens. Table~\ref{tab:layer_sweep} reports capture-condition probes across layers. Log face size is predicted with $R^2$ up to 0.96. The V-JEPA within-speech dynamics give $R^2$ of 0.51 and 0.45 for log face size.

\begin{table}[h]
\centering
\small
\caption{Capture-condition probes for PE-Core and V-JEPA 2.1 across layers. Values are cross-validated $R^2$ for log face size and log frame width on 12,521 speech clips from training and validation games. The clip pool differs from that of main Table~\mainref{tab:visual}.}
\label{tab:layer_sweep}
\fitwidth{
\begin{tabular}{@{}lcc@{}}
\toprule
Representation & $R^2$ face size & $R^2$ frame width \\
\midrule
\multicolumn{3}{@{}l}{\emph{PE-Core-L14-336, face crops, clip mean of 16 frames}} \\
Layer 6, patch mean & 0.96 & 0.75 \\
Layer 6, CLS & 0.94 & 0.70 \\
Layer 12, patch mean & 0.96 & 0.78 \\
Layer 12, CLS & 0.96 & 0.76 \\
Layer 18, patch mean & 0.93 & 0.74 \\
Layer 18, CLS & 0.96 & 0.78 \\
Layer 24, patch mean & 0.85 & 0.61 \\
Layer 24, CLS & 0.93 & 0.75 \\
Attention pool (CLIP embedding) & 0.91 & 0.66 \\
Full frame, attention pool & 0.71 & 0.75 \\
\midrule
\multicolumn{3}{@{}l}{\emph{V-JEPA 2.1 ViT-L, face crops, clip mean of tubelet tokens}} \\
Layer 12 of 24 & 0.88 & 0.71 \\
Layer 18 of 24 & 0.84 & 0.68 \\
Layer 24 of 24 & 0.79 & 0.63 \\
Layer 24, mean + s.d. over time & 0.75 & 0.56 \\
Layer 24, within-speech dynamics & 0.45 & 0.28 \\
Layer 18, within-speech dynamics & 0.51 & 0.36 \\
\midrule
\multicolumn{3}{@{}l}{\emph{References}} \\
EmotiEff face, clip mean & 0.37 & 0.26 \\
ImageBind video & 0.79 & 0.80 \\
E5 text embedding of the speech & 0.00 & 0.00 \\
\bottomrule
\end{tabular}

}
\end{table}

\paragraph{Capture probe on a common pool.} The face-size column of Table~\mainref{tab:visual} uses 1,785 voter speeches from 705 accounts in 319 validation games. Each voter has an earlier speech in the same game, so within-person change and Social-JEPA surprise are available for every clip. The probe uses game-grouped five-fold ridge regression of log median face width in pixels on each representation.

\paragraph{Temporal heads.} A linear screen of 58 configurations (PE and V-JEPA layers, within-speech dynamics, versions relative to the player's earlier-day speeches, and versions with capture quality regressed out) and 56 head runs (mean, attention, transformer and one-dimensional convolutional pooling over the token sequence of the voter's speech, on top of a fixed E0 logit) were evaluated on validation only, where the heads changed AUROC by $-0.1$ to $+0.2$ points. Table~\ref{tab:temporal} lists the locked rows scored on the holdout. None improves on its base on the holdout; V-JEPA dynamics tokens in place of the ImageBind video tokens lower the text + audio + video transformer by 0.9 points [$-1.7$, $-0.1$] there and change it by $+0.4$ [0.0, 0.7] under the target-account robustness protocol, and capture-quality covariates alone change nothing.

\begin{table}[h]
\centering
\small
\caption{Temporal visual heads and dynamics tokens do not yield a consistent gain across the historical and target-account evaluations. Holdout AUROC is in \%. Val.: validation AUROC. $\Delta$: paired difference to the base, in points, with game-bootstrap 95\% intervals, on the holdout and under the target-account robustness protocol. The attention head reads V-JEPA tokens relative to the player's earlier-day speeches; the two transformer rows replace the ImageBind video tokens of the base by V-JEPA dynamics tokens (the mean absolute difference between consecutive tubelet tokens of each speech). Frozen E5 text: E5 embeddings of the day's speeches pooled as in the order ablation, not the fine-tuned model. Head and transformer rows are means over three seeds.}
\label{tab:temporal}
\fitwidth{
\begin{tabular}{@{}llcccc@{}}
\toprule
Model & Base & Val. & Holdout & Holdout $\Delta$ [95\% CI] & Target-acc. $\Delta$ [95\% CI] \\
\midrule
V-JEPA dynamics, linear & E0 & 71.0 & 70.4 & $-$0.1 [$-$0.3, 0.1] & +0.1 [$-$0.0, 0.3] \\
Attention head over V-JEPA tokens & E0 & 71.1 & 70.2 & $-$0.3 [$-$0.7, 0.0] & $-$0.3 [$-$0.6, $-$0.0] \\
Attention head over V-JEPA tokens & E0 + frozen E5 text & 71.4 & 69.9 & $-$0.1 [$-$0.3, 0.1] & $-$1.0 [$-$1.6, $-$0.4] \\
Transformer, V-JEPA dynamics tokens only & ImageBind video tokens & 69.9 & 69.3 & $-$0.7 [$-$1.9, 0.4] & +0.1 [$-$0.7, 0.8] \\
Transformer, text + audio + V-JEPA dynamics & text + audio + ImageBind video & 69.8 & 69.0 & $-$0.9 [$-$1.7, $-$0.1] & +0.4 [0.0, 0.7] \\
ImageBind video of the voter's speech (reference) & E0 & 70.7 & 70.7 & +0.2 [$-$0.1, 0.4] & +0.2 [$-$0.0, 0.5] \\
EmotiEff face of the voter's speech (reference) & E0 & 70.8 & 70.4 & $-$0.2 [$-$0.4, 0.1] & $-$0.1 [$-$0.3, 0.1] \\
Capture-quality covariates (control) & E0 & 70.9 & 70.6 & 0.0 [$-$0.1, 0.2] & +0.1 [$-$0.1, 0.3] \\
\bottomrule
\end{tabular}

}
\end{table}

\paragraph{Within-person change.} The first differenced representation concatenates deviations from two references: the same player's earlier-day speeches in the current game and the account's other games with an earlier start time, together with availability and standardized-deviation statistics. Temporal-bin features use the same-game reference when available and otherwise the account reference. Game start is the earliest clip timestamp. Account references use the full unlabeled clip manifest, including clips outside the training partition; PCA is fitted only on training clips. This is a visual-history audit with cross-partition reference media, not a train-only reference protocol. The primary T/O comparisons do not use these visual reference features. The ladder of Table~\ref{tab:within_person} then adds temporal change within the speech, an MLP head, a ranking loss on matched pairs of decisions by the same account, and account-adversarial training. No rung improves on E0 on the holdout, and the rungs with temporal change lose 1.5 and 1.3 points under the target-account robustness protocol.

\begin{table}[h]
\centering
\small
\caption{Forecasting and face-size probes for within-person features and account-adversarial heads. Additions to E0 report $\Delta$AUROC in points with 95\% game-bootstrap intervals for the holdout and target-account robustness evaluations. The face-size probe uses 6,678 training and validation voter speeches with a same-player reference. MLP forecasting rows use three-seed ensembles. The probe uses the hidden layer of the seed-0 head.}
\label{tab:within_person}
\fitwidth{
\begin{tabular}{@{}lccc@{}}
\toprule
Added to E0 & Holdout $\Delta$ [95\% CI] & Target-account $\Delta$ [95\% CI] & $R^2$ face size \\
\midrule
\multicolumn{4}{@{}l}{\emph{V-JEPA 2.1}} \\
Absolute clip features & 0.0 [$-$0.3, 0.4] & $-$0.4 [$-$0.8, 0.0] & 0.71 \\
Within-person change & $-$0.2 [$-$0.7, 0.3] & $-$0.6 [$-$1.2, $-$0.0] & 0.13 \\
\quad + temporal change & $-$0.4 [$-$1.3, 0.4] & $-$1.5 [$-$2.4, $-$0.7] & 0.34 \\
\quad\quad MLP head & +0.1 [$-$0.1, 0.2] & $-$0.1 [$-$0.1, 0.0] & 0.14 \\
\quad\quad + matched same-account pairs & +0.1 [$-$0.2, 0.3] & $-$0.0 [$-$0.0, 0.0] & 0.14 \\
\quad\quad + account-adversarial & +0.1 [$-$0.1, 0.2] & $-$0.0 [$-$0.0, 0.0] & 0.12 \\
\midrule
\multicolumn{4}{@{}l}{\emph{PE-Core}} \\
Absolute clip features & +0.1 [$-$0.2, 0.4] & $-$0.0 [$-$0.3, 0.3] & 0.83 \\
Within-person change & +0.2 [$-$0.4, 0.7] & $-$0.3 [$-$0.7, $-$0.0] & 0.19 \\
\quad + temporal change & $-$0.7 [$-$1.4, 0.1] & $-$1.3 [$-$2.1, $-$0.5] & 0.29 \\
\quad\quad MLP head & 0.0 [$-$0.1, 0.1] & $-$0.0 [$-$0.2, 0.1] & 0.14 \\
\quad\quad + matched same-account pairs & 0.0 [$-$0.2, 0.2] & $-$0.0 [$-$0.2, 0.2] & 0.15 \\
\quad\quad + account-adversarial & $-$0.0 [$-$0.2, 0.1] & $-$0.0 [$-$0.3, 0.3] & 0.14 \\
\bottomrule
\end{tabular}

}
\end{table}

\paragraph{Self-supervised latent prediction (Social-JEPA).} We test whether residuals from predicting visual representations contain additional forecasting information. Visible strategic behavior need not produce a large residual under this pretext objective. We trained small transformer predictors on the training games, with early stopping on the pretext loss of the validation games and no labels, in the 256-dimensional PCA space of the last V-JEPA layer: (a) the second half of a speech from its first half; (b) a player's speech from the same player's speech on an earlier day, with or without the public events of the day; (c) task (a) with the speech of the player's accuser of the day added. The predictors beat copying the context (Table~\ref{tab:sj_pretext}), but 93\% of the margin of (b) is matched by a shrunk copy, the public events add nothing, and the accuser's speech makes the prediction slightly worse than an empty slot. Their surprise scalars, residuals and states add nothing to E0 on the holdout and lower AUROC under the target-account robustness protocol (Table~\ref{tab:sj_downstream}).

\begin{table}[h]
\centering
\small
\caption{Social-JEPA beats a simple copy baseline for within-speaker prediction, but public events and accuser speech do not improve the corresponding pretext objectives. Validation results: mean squared error in the 256-dimensional PCA space of the last V-JEPA layer. Copy: the mean of the context (the first half of the speech for (a), the player's earlier speech for (b)); shrunk copy: a per-dimension affine map of the copy fitted on training clips; account mean: the mean of the account's training clips from other games. Last column: model minus copy with a game-bootstrap 95\% interval; in the $^\dagger$rows, model with minus model without the public events for (b), and true accuser minus an empty accuser slot for (c). Positive values mean that the added input makes the prediction worse.}
\label{tab:sj_pretext}
\fitwidth{
\begin{tabular}{@{}lcccccc@{}}
\toprule
Pretext task (validation games) & $n$ & Model & Copy & Shrunk copy & Account mean & Model $-$ control [95\% CI] \\
\midrule
(a) Next half of the same speech & 6,481 & 0.544 & 0.601 & 0.582 & 0.793 & $-$0.0572 [$-$0.0592, $-$0.0552] \\
(b) Next appearance of the same player & 3,307 & 0.337 & 0.375 & 0.340 & 0.448 & $-$0.0386 [$-$0.0435, $-$0.0343] \\
\quad (b) + public events of the day$^\dagger$ & 3,307 & 0.337 & -- & -- & -- & +0.0004 [$-$0.0006, 0.0016] \\
(c) Cross-speaker: accuser speech$^\dagger$ & 5,096 & 0.542 & -- & -- & -- & +0.0007 [0.0005, 0.0009] \\
\bottomrule
\end{tabular}

}
\end{table}

\begin{table}[h]
\centering
\small
\caption{Better within-speaker feature prediction does not translate into improved switch forecasting with the tested Social-JEPA features. Additions to the linear model: holdout AUROC in \% and paired $\Delta$ in points with game-bootstrap 95\% intervals, on the holdout and under the target-account robustness protocol. Surprise scalars: the prediction errors of the pretext models with their copy controls, the gains from public events and from the accuser, and availability flags. Residuals, predictor states and the V-JEPA backbone enter through 16 principal components chosen on validation. Frozen E5 text: E5 embeddings of the day's speeches pooled as in the order ablation, not the fine-tuned model.}
\label{tab:sj_downstream}
\fitwidth{
\begin{tabular}{@{}llccc@{}}
\toprule
Added to the switch model & Base & Holdout & Holdout $\Delta$ [95\% CI] & Target-acc. $\Delta$ [95\% CI] \\
\midrule
Surprise scalars & E0 & 70.4 & $-$0.1 [$-$0.8, 0.5] & $-$0.8 [$-$1.4, $-$0.3] \\
Prediction residuals & E0 & 69.7 & $-$0.8 [$-$1.8, 0.2] & $-$1.3 [$-$2.4, $-$0.3] \\
Predictor states & E0 & 70.0 & $-$0.5 [$-$1.5, 0.5] & $-$2.2 [$-$3.1, $-$1.3] \\
V-JEPA backbone (reference) & E0 & 69.9 & $-$0.7 [$-$1.5, 0.1] & $-$0.8 [$-$1.5, $-$0.2] \\
Surprise scalars & E0 + frozen E5 text & 70.1 & 0.0 [$-$0.3, 0.4] & $-$0.7 [$-$1.1, $-$0.3] \\
\bottomrule
\end{tabular}

}
\end{table}

\paragraph{Interpretation.} Deception studies address a different endpoint from nomination--vote forecasting; their cue strengths do not explain our action-prediction results. Our controls show that the webcam stream contains visible speaking and laughter. Self-supervised and contrastive representations reflect capture conditions. Within-person and temporal processing do not establish a stable forecasting gain. These observations motivate direct evaluation of event-level gaze, gesture, head movement and facial displays; they do not establish whether such cues would improve this target.


\section{Hidden-role inference}
\label{sec:suppl_hr}
\label{sec:results_role}

\paragraph{Cross-validation.} Logistic probes on individual ordinary speeches are evaluated on held-out games of train and validation (68,419 speeches). E5 text reaches AUROC 0.572 [0.567, 0.577], emotion-audio 0.547 [0.541, 0.553], and face features 0.518 [0.511, 0.525]. Comparing the same account's speeches across factions on an exploratory account-disjoint split (1,102 test pairs from 155 accounts), text reaches 0.599; adding emotion-audio features changes AUROC by $+0.017$ [$-0.008$, 0.043] and adding face features by $-0.013$ [$-0.039$, 0.012].

\paragraph{Historical holdout.} On the 5,701 ordinary speeches of the 189 holdout games (Table~\ref{tab:hiddenrole}), Qwen3-VL-4B fine-tuned on 17,126 training speeches with the recipe of the voter branch reaches 0.553 from the transcript and 0.540 from frames + transcript, a difference of $-1.3$ [$-2.3$, $-0.2$] points. A logistic probe on frozen layers of the same model reaches 0.576, E5 text 0.562, voice 0.563 and face 0.512. The faction signal in a single speech is weak for every representation; as in cross-validation, language and voice lead and face trails.

\begin{table}[h]
\centering
\small
\caption{Hidden faction is only weakly predictable from one speech; adding frames to the fine-tuned text model reduces holdout AUROC. Results use 5,701 speeches from 189 frozen holdout games. Top: faction AUROC in \% on validation and on the holdout with game-bootstrap 95\% intervals. Bottom: paired differences in AUROC points. Probes are logistic regressions; the fine-tuned models use the recipe of the voter branch with seed 0.}
\label{tab:hiddenrole}
\fitwidthv{
\begin{tabular}{@{}l@{}}
\begin{tabular}{@{}lcc@{}}
\toprule
Hidden role from one speech & Validation & Holdout AUROC [95\% CI] \\
\midrule
Frozen Qwen3-VL-4B layers (probe, layer-24 mean) & 59.0 & 57.6 [55.7, 59.5] \\
E5 text (probe) & 57.7 & 56.2 [54.4, 57.9] \\
Voice, GigaAM-Emo (probe) & 56.5 & 56.3 [54.1, 58.3] \\
Fine-tuned Qwen3-VL-4B, text & 55.2 & 55.3 [53.2, 57.3] \\
Fine-tuned Qwen3-VL-4B, frames + text & 53.4 & 54.0 [51.8, 56.1] \\
Face, EmotiEff (probe) & 52.6 & 51.2 [48.8, 53.6] \\
\bottomrule
\end{tabular}\\[8pt]
\begin{tabular}{@{}lcc@{}}
\toprule
Paired, AUROC points & Validation & Holdout [95\% CI] \\
\midrule
Fine-tuned: frames + text $-$ text & $-$1.9 & $-$1.3 [$-$2.3, $-$0.2] \\
Fine-tuned text $-$ E5 probe & $-$2.5 & $-$0.9 [$-$2.6, 0.9] \\
Frozen layers $-$ E5 probe & +1.4 & +1.5 [0.0, 2.9] \\
Frozen layers: frames + text $-$ text & $-$0.0 & 0.0 [$-$0.7, 0.7] \\
\bottomrule
\end{tabular}
\end{tabular}

}
\end{table}

\section{Role-claim diagnostic: audits}
\label{sec:role_claim_audit}

The weak-label role-consistency endpoint detects an explicit first-person ASR phrase (``I am the sheriff'' or ``I am civilian'') that disagrees with the role in the game log. This section documents the locked evaluation, the inputs that did not help, the account audits. The claim-speech setting uses the complete speech clip containing the claim, together with eligible prior public context; its boundary is the end of that speech, not the instant of the claim phrase.

\begin{table}[h]
\centering
\small
\caption{The text role probe improves claim-consistency prediction over structure; multimodal fusion does not improve on the text-based comparator at the same observation horizon. Later game events improve the full-record result. The 406 held-out claims comprise 193 sheriff and 213 civilian claims; 48.3\% contradict the logged role. AUROC in \%; $\Delta$ is the paired game-bootstrap difference over the named reference. The first fusion uses information available by the end of the claim-containing speech; the full-record fusion also uses later public game events. Labels are rule-derived from ASR and are not manual truthfulness annotations.}
\label{tab:role_claim}
\resizebox{\linewidth}{!}{
\begin{tabular}{@{}lccl@{}}
\toprule
Model & AUROC & $\Delta$ [95\% CI] & over \\
\midrule
Claim-type rule & 69.6 & -- & -- \\
Structure & 71.4 & -- & -- \\
Text role probe & 75.3 & +3.9 [0.8, 6.9] & structure \\
\quad + face & 73.8 & $-$1.4 [$-$2.7, $-$0.1] & structure + text probe \\
Fusion, by end of claim speech$^\dagger$ & 74.1 & $-$1.1 [$-$2.7, 0.3] & structure + text probe \\
Game log, full record & 77.3 & +5.9 [2.5, 9.4] & structure \\
Fusion, full record$^\dagger$ & 80.3 & +6.3 [2.9, 9.7] & claim-speech fusion \\
\bottomrule
\end{tabular}

}
\end{table}

\paragraph{Samples.} The first-person phrase rule described above selects 1,910 claims from 1,365 games and 704 account keys: 1,220, 284 and 406 claims from 876, 208 and 281 games in train, validation and test. Among the 711 sheriff claims of train and validation, 234 are made by the real sheriff, 183 by the don, 91 by a mafia player and 203 by a civilian; among the 793 civilian claims, 521 are made by civilians, 53 by the sheriff, 155 by mafia players and 64 by the don. Test labels were not read for these counts.

\paragraph{Claim localization.} Whisper large-v3~\cite{radford2023whisper} produced word timestamps for every claim clip. The claim phrase, the pronoun followed by the claim word, was found in the word stream of 1,572 of the 1,910 clips; for the rest we used the claim word alone within 15\,s of the position estimated from the word index, or that estimate. Whisper only locates the phrase: the transcript that defines a claim and its label remains the GigaAM one.

\paragraph{Components.} \emph{Structure}: claim type, day, seat, log duration, log word count, relative claim position, and 19 counts of public context before the claim (earlier sheriff and civilian claims, mentions of the claimant's seat with a color word, nominations and first votes of earlier days), each also multiplied by the claim type. \emph{Face}: 768-dimensional EmotiEffLib features at 5 frames per second, averaged inside $\pm$2\,s of the claim phrase, minus the mean over the same player's earlier speeches and the claim clip outside $\pm$5\,s; 115 clips have no detected face inside the window and use the four nearest frames. \emph{Voice}: layer 12 of an emotion wav2vec~2.0 encoder~\cite{wagner2023dawn}, averaged inside $\pm$3\,s of the claim, minus the mean over the rest of the clip. Face and voice families are logistic models on structure plus 64 principal components. \emph{Text role probe}: a one-hidden-layer classifier of the four roles on frozen embeddings of the GigaAM transcript, one per encoder (multilingual-E5-large~\cite{wang2024multilingual}, BGE-M3~\cite{chen2024bgem3}, ru-en-RoSBERTa, USER-bge-m3), trained on the 68,419 ordinary speeches of train and validation games that are not claim clips; log-probabilities are averaged over encoders and enter a logistic second stage as three contrasts (black, sheriff, don) with claim-type interactions. \emph{Game log} (full record only): 24 public counts for the claimant, namely nominations and votes received and made before and after the claim, the last day on which the seat speaks, whether it left by vote or overnight, and amounts of speech. \emph{Text role probes, all speeches} (full record only): the same probes averaged over all speeches of the claimant and compared with the other seats of the game.

\paragraph{Exclusion by game.} One game has exactly one sheriff and three black players, so claims of one game are never on both sides of a fold. The score of a claim in fold $k$ comes from role probes that saw no speech of the games of fold $k$, and from a second stage fitted on claims of the other folds whose probe outputs come from probes that saw neither fold. Test scores come from probes fitted on all train and validation games. No clip of a test game enters any fit.

\paragraph{Selection and locking.} The primary fusion at each information horizon was selected by game-grouped cross-validated AUROC on 1,504 train and validation claims, among 24 fusions for the claim-speech setting and 8 for the full record. A visual family was required and the simpler fusion was preferred within 0.003. Each selected fusion was locked with hashes of its evaluation code and inputs before evaluation. The two horizons were scored separately; this partition had also been used in the earlier exploratory pilot described below. Account audits read test labels only for analyses that select no model. The threshold is 0.5 on the stacked probability and was not tuned.

\begin{table}[h]
\centering
\small
\caption{Aggregate claim-consistency scores conceal differences between sheriff and civilian claims. Results also isolate 107 claims from accounts without a training or validation claim. Cross-validated AUROC on train and validation next to test AUROC with its game-bootstrap 95\% interval; per claim type and for the 107 claims of accounts without a claim in train or validation: ACC / F1 / AUROC. All values in \%.}
\label{tab:role_claim_types}
\resizebox{\linewidth}{!}{
\begin{tabular}{@{}lccccc@{}}
\toprule
Input & CV AUROC & Test AUROC [95\% CI] & Sheriff claims & Civilian claims & Unseen accounts \\
 & (1,504) & (406) & (193) & (213) & (107) \\
\midrule
\multicolumn{6}{@{}l}{\emph{Claim-speech setting}} \\
Structure and public context & 70.9 & 71.4 [66.1, 76.2] & 68.9 / 81.2 / 61.7 & 70.0 / 0.0 / 47.9 & 67.3 / 71.1 / 69.5 \\
\quad + sentence embedding of the speech & 70.6 & 72.9 [67.7, 77.6] & 67.9 / 79.5 / 63.8 & 68.5 / 2.9 / 54.7 & 64.5 / 67.8 / 71.8 \\
\quad + face, claim window & 71.4 & 68.9 [63.1, 74.1] & 64.8 / 77.5 / 56.2 & 67.1 / 7.9 / 46.2 & 57.9 / 61.5 / 60.8 \\
\quad + voice, claim window & 71.3 & 70.8 [65.8, 75.4] & 64.2 / 76.9 / 53.9 & 68.1 / 10.5 / 55.6 & 60.7 / 63.2 / 66.9 \\
Text role probe & 74.3 & 75.3 [69.8, 80.1] & 67.9 / 79.7 / 67.5 & 70.4 / 0.0 / 59.3 & 67.3 / 70.1 / 76.5 \\
Fusion without face and voice & 73.8 & 75.2 [69.8, 80.0] & 68.4 / 80.1 / 67.9 & 70.4 / 0.0 / 58.8 & 67.3 / 70.1 / 76.4 \\
\textbf{Fusion (locked)} & 75.0 & 74.1 [68.6, 78.9] & 69.4 / 80.4 / 63.5 & 70.4 / 0.0 / 58.0 & 68.2 / 71.2 / 73.2 \\
\midrule
\multicolumn{6}{@{}l}{\emph{Full game record}} \\
Game log & 78.1 & 77.3 [72.4, 81.8] & 71.0 / 80.4 / 68.5 & 70.0 / 25.6 / 65.6 & 68.2 / 70.7 / 73.2 \\
Text role probes, all speeches & 76.3 & 78.6 [73.3, 83.2] & 69.4 / 78.9 / 71.9 & 71.8 / 14.3 / 67.9 & 72.0 / 73.2 / 80.7 \\
Fusion without face and voice & 81.1 & 81.0 [76.1, 85.4] & 75.1 / 82.7 / 75.7 & 72.3 / 30.6 / 71.7 & 75.7 / 77.6 / 82.5 \\
\textbf{Fusion (locked)} & 81.6 & 80.3 [75.3, 84.9] & 74.1 / 81.8 / 74.6 & 71.4 / 29.9 / 71.9 & 72.9 / 74.8 / 80.0 \\
\bottomrule
\end{tabular}

}
\end{table}

\begin{table}[h]
\centering
\small
\caption{Text role information and later public events improve claim-consistency prediction; face and voice do not establish an added benefit in the locked fusions. Paired AUROC differences are in points [95\% game-bootstrap CI]; subgroup intervals show the uncertainty within claim types.}
\label{tab:role_claim_gains}
\resizebox{\linewidth}{!}{
\begin{tabular}{@{}llccc@{}}
\toprule
Model & Reference & All claims & Sheriff claims & Civilian claims \\
\midrule
Text role probe & structure & $+3.9$ [$+0.8$, $+6.9$] & $+5.8$ [$-4.4$, $+15.7$] & $+11.4$ [$+1.6$, $+21.4$] \\
Structure + sentence embedding & structure & $+1.5$ [$-1.1$, $+4.1$] & $+2.1$ [$-6.1$, $+9.8$] & $+6.8$ [$-1.6$, $+15.3$] \\
Structure + face & structure & $-2.5$ [$-5.3$, $+0.3$] & $-5.5$ [$-13.9$, $+2.8$] & $-1.7$ [$-10.4$, $+6.9$] \\
Structure + voice & structure & $-0.6$ [$-3.2$, $+2.2$] & $-7.8$ [$-15.2$, $-0.5$] & $+7.7$ [$-0.9$, $+16.1$] \\
Structure + text role probe + face & structure + text role probe & $-1.4$ [$-2.7$, $-0.1$] & $-1.9$ [$-5.9$, $+1.8$] & $-4.4$ [$-8.8$, $-0.2$] \\
Claim-speech fusion & structure + text role probe & $-1.1$ [$-2.7$, $+0.3$] & $-4.4$ [$-9.3$, $+0.1$] & $-0.9$ [$-6.2$, $+4.3$] \\
Game log & structure & $+5.9$ [$+2.5$, $+9.4$] & $+6.8$ [$-3.1$, $+16.8$] & $+17.7$ [$+10.1$, $+25.2$] \\
Text role probes, all speeches & text role probe & $+3.3$ [$+0.4$, $+6.1$] & $+4.4$ [$-2.0$, $+11.0$] & $+8.6$ [$+0.3$, $+17.1$] \\
Fusion, full record & fusion, full record, without face and voice & $-0.7$ [$-1.5$, $+0.0$] & $-1.1$ [$-2.8$, $+0.6$] & $+0.2$ [$-1.5$, $+1.9$] \\
Fusion, full record & claim-speech fusion & $+6.3$ [$+2.9$, $+9.7$] & $+11.1$ [$+3.0$, $+19.1$] & $+14.0$ [$+6.0$, $+22.4$] \\
\bottomrule
\end{tabular}

}
\end{table}

\begin{figure}[h]
  \centering
  \includegraphics[width=.4\linewidth]{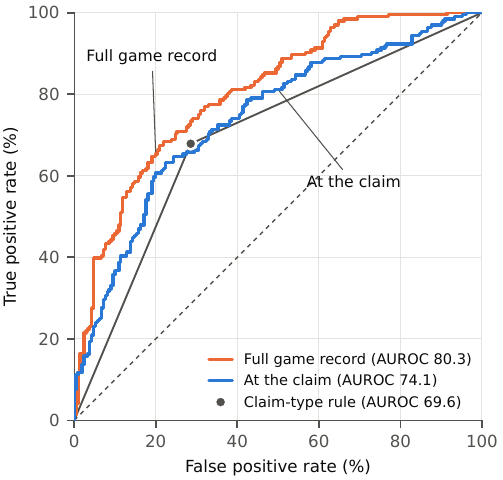}
  \caption{Access to later public events improves the full-record fusion over the claim-speech fusion. ROC curves use the same 406 held-out claims; the marked point is the claim-type rule. Each fusion was scored once, and the two fusions use different observation horizons.}
  \label{fig:role_claim_roc}
\end{figure}

\paragraph{Held-out results.} Tables~\ref{tab:role_claim_types} and~\ref{tab:role_claim_gains} give the full breakdown and Figure~\ref{fig:role_claim_roc} the ROC curves. Cross-validation and test AUROC differ by at most 1.3 points for the two locked fusions. The text role probe and whole-game text probes exceed their cross-validated AUROC on test (75.3 against 74.3 and 78.6 against 76.3); the game log loses 0.8 points, and the face family loses 2.5 points relative to cross-validation. At threshold 0.5, claim-speech models predict almost no civilian claim as contradictory (F1 between 0.0 and 10.5 within civilian claims), so their performance is mainly in ranking.

\paragraph{Inputs that did not help.} Table~\ref{tab:role_claim_negative} lists the train/validation comparisons. Apart from text role probes, no claim-speech input raises AUROC inside both claim types by more than four points. These gains were selected among many variants on the same 1,504 claims (about 190 voice and 116 face feature variants). Zero-shot Qwen3-32B readings of the claim-containing speech and of the prior public record stay within 3.2 points of structure inside either claim type. Generic DINOv2 ViT-L face features, tested under an earlier account-grouped protocol on 1,780 claims, score 0.502 and 0.496 within the two claim types.

\begin{table}[h]
\centering
\small
\caption{The text role probe is the strongest individual input in the validation search for the claim-speech diagnostic. Candidate inputs: game-grouped cross-validated AUROC on the 1,504 train and validation claims. Each row is a model on structure plus the named input, or a probe with its own second stage. Rows marked ``used'' are components of the locked claim-speech fusion. ``Claim speech'' denotes an upper observation horizon at the end of the claim-containing speech, not the instant of the claim; individual features may use shorter windows.}
\label{tab:role_claim_negative}
\resizebox{.82\linewidth}{!}{
\begin{tabular}{@{}llccc@{}}
\toprule
Input & Boundary & AUROC & Sheriff claims & Civilian claims \\
\midrule
Reference: structure and public context & claim speech & 70.9 & 54.3 & 51.8 \\
\midrule
\multicolumn{5}{@{}l}{\emph{Text}} \\
Sentence embedding of the speech & claim speech & 70.6 & 55.4 & 53.0 \\
Claim pragmatics judged by an LLM, ten questions & claim speech & 71.2 & 55.3 & 53.0 \\
LLM reading of the game before the claim & claim speech & 71.5 & 57.5 & 51.9 \\
LLM reading, plus the rest of the game day & end of day & 71.7 & 57.0 & 53.2 \\
Text role probe on the claim clip (used) & claim speech & 74.3 & 64.4 & 57.8 \\
Text role probes on every seat heard so far & claim speech & 73.3 & 61.8 & 56.4 \\
Probe on what others said about the claimant & claim speech & 70.8 & 55.2 & 49.9 \\
\midrule
\multicolumn{5}{@{}l}{\emph{Public context}} \\
Claim history, table state, accusation counts & claim speech & 69.4 & 55.4 & 50.8 \\
Form of the claim and earlier consensus & claim speech & 70.2 & 59.8 & 50.3 \\
Reactions of the table after the claim & end of day & 71.4 & 60.0 & 48.6 \\
\midrule
\multicolumn{5}{@{}l}{\emph{Face and head}} \\
Face-expression features, claim window (used) & claim speech & 71.4 & 55.7 & 58.0 \\
Face-expression classifier logits & claim speech & 71.9 & 55.7 & 55.0 \\
Blendshapes & claim speech & 69.8 & 52.1 & 50.8 \\
Head pose, gaze, blink and mouth statistics & claim speech & 70.6 & 54.5 & 51.8 \\
Face-box track and crop motion & claim speech & 71.1 & 54.5 & 53.0 \\
Video transformer on the face-crop clip & claim speech & 70.9 & 55.6 & 54.2 \\
Face video masked autoencoder & claim speech & 70.4 & 55.6 & 52.0 \\
Image-text zero-shot scores of face crops & claim speech & 71.1 & 54.4 & 53.7 \\
Temporal convolution over the claim window & claim speech & 71.7 & 56.9 & 53.7 \\
Video role probe on clip vectors & claim speech & 71.0 & 50.6 & 55.0 \\
\midrule
\multicolumn{5}{@{}l}{\emph{Voice}} \\
Emotion speech encoder, claim window (used) & claim speech & 71.3 & 57.8 & 54.7 \\
Pause, duration and speaking-rate timing & claim speech & 70.1 & 54.1 & 50.6 \\
Pitch, energy and voice quality & claim speech & 70.0 & 53.6 & 48.6 \\
Audio role probe on clip vectors & claim speech & 71.2 & 53.4 & 53.3 \\
\bottomrule
\end{tabular}

}
\end{table}

\paragraph{Account audits.} The split is game-disjoint and accounts repeat: the 406 test claims come from 270 account keys, and the probe pool holds 20,983 speeches of these accounts from training games. We refitted the text role probe after removing every such speech from the pool (47,436 remain) and every claim of these accounts from the second stage (787 of 1,504 remain). Held-out AUROC is 0.755 after the purge against 0.753 before it (0.664 against 0.675 on sheriff claims, 0.615 against 0.593 on civilian claims). Removing the same numbers of speeches and claims at random gives 0.749 on average over ten replicates (range 0.734 to 0.755). Removing prior observations of the test accounts did not reduce aggregate AUROC in this audit, although subgroup results changed. Two subgroups of the locked scores point the same way but are small: the probe reaches 0.765 on the 107 test claims of accounts without a claim in train or validation, and 0.891 (game-bootstrap interval [0.678, 1.000]) on the 16 claims of accounts without any seat in a training game. Account keys are unverified hashes, so these audits concern account keys, not verified persons.

\paragraph{What the text role probe separates.} On the sheriff claims of train and validation, the out-of-game sheriff evidence of the probe separates the real sheriff from a civilian with AUROC 0.707 and from a mafia player with 0.693, but from the don with only 0.561. A label permutation inside claim types (200 draws) gives $p=0.005$ for AUROC inside either claim type.

\paragraph{Full record, train and validation only.} A role model on the public log of a seat, trained on all 23,082 seats of the train and validation games with the same exclusion by game, raises the cross-validated AUROC of the full-record fusion from 0.816 to 0.827 (paired difference 0.011 [0.003, 0.020]). This specification was not locked and not scored on the test split.

\paragraph{Form of the detected claims.} A machine-assisted inspection suggested that most detected claims are direct, but we do not treat these judgments as label validation; quotations, negation, conditional language, ASR errors and claim-span errors remain unresolved. The role-claim track is therefore a weak-label diagnostic, not a validated measure of false claims.

\section{Matched discussion and account-disjoint evaluations}
\label{sec:factor_account_audit}

\paragraph{Matched O-branch inputs.} We retrain the same O architecture with three seeds under four input conditions, varying other-player speech and prior-day history in the O prompt. All variants use the original training split and a fixed one-epoch checkpoint. A separate TabM+T+O stack is fitted for each configuration on the same 1,000 validation decisions. The historical and game-disjoint replication evaluations use their corresponding T anchors. E0 retains public history and shallow ASR mention counts in every condition. These are conditional prediction comparisons, not interventions on participants’ speech.

\begin{table*}[t]
\centering
\small
\caption{
Matched O-branch factorization on the historical and game-disjoint
replication cohorts. Rows are complete TabM+T+O stacks. Speech and
prior-day history are varied in O; E0 retains public history and
shallow ASR features. Each O configuration uses three seeds and fixed
one-epoch checkpoints. A separate logistic stack is fitted for each
configuration on the same 1,000 validation decisions. Differences
are in AUROC; intervals are paired 95\% game-bootstrap confidence
intervals and condition on the fitted models and stacks.
}
\label{tab:factor_account_audit}
\begin{tabular}{@{}llcc@{}}
\toprule
Speech in O & History in O & Historical & Replication \\
\midrule
Absent  & Absent  & 0.7515 & 0.7360 \\
Present & Absent  & 0.7604 & 0.7532 \\
Absent  & Present & 0.7518 & 0.7366 \\
Present & Present & 0.7603 & 0.7504 \\
\midrule
\multicolumn{4}{@{}l}{\textit{Conditional differences in AUROC}} \\
Speech, history present
    & & +0.0085 & +0.0138 \\
    & & $[-0.0011, +0.0182]$ & $[+0.0073, +0.0207]$ \\
History, speech present
    & & $-0.0001$ & $-0.0028$ \\
    & & $[-0.0032, +0.0033]$ & $[-0.0048, -0.0009]$ \\
Speech, history absent
    & & +0.0089 & +0.0172 \\
    & & $[-0.0014, +0.0195]$ & $[+0.0104, +0.0245]$ \\
History, speech absent
    & & +0.0003 & +0.0006 \\
    & & $[-0.0004, +0.0010]$ & $[+0.0002, +0.0010]$ \\
\bottomrule
\end{tabular}
\end{table*}

On replication, adding other-player speech with history present
increases AUROC by $0.0138$ with a positive paired interval. The
corresponding historical interval includes zero. The history contrast
with speech present is negative on replication, but its magnitude is
small. These post-hoc conditional comparisons do not identify causal
effects, and the intervals do not account for the full set of model
selection and multiple comparisons.

\paragraph{Frozen models on new account groups.} Selection starts from a manifest of 83 historical games with no account group in the original training or validation games. The existing primary-task eligibility and media/ASR checks retain 53 games. Excluding the earlier 400-game replication inventory leaves 52. We order these by SHA-256 of the string \texttt{mafia-strict-account-test-50-v1:} followed by the game ID and take the first 50. This final ranking uses game IDs, not outcomes or model scores. The selected IDs and decision manifest were hash-locked before scoring these models. Earlier historical inspection remains a limitation; this rule does not make the cohort a blinded test. The resulting cohort contains 50 games, 374 eligible decisions and 157 target account groups. No account group in its games appears in the original training or validation games. Account groups are pseudonymous keys rather than verified individuals. We use the existing replication-series TabM, T and O models and validation-fitted stack without fitting on this cohort. Table~\ref{tab:account_audit} reports AUROC, within-count AUROC and paired game-bootstrap intervals from 2,000 resamples. Account-cluster sensitivity intervals for T and O AUROC gains are [1.18, 5.99] and [$-0.46$, 3.39] points, respectively.

\begin{table}[h]
\centering
\small
\caption{Frozen models retain a positive target-speech gain on unseen account groups; the additional O gain is uncertain. No model or stack is refitted on this cohort. Paired differences are in AUROC points with 95\% game-bootstrap intervals.}
\label{tab:account_audit}
\begin{tabular}{lcc}
\toprule
Model & AUROC & Within-count AUROC \\
\midrule
TabM & 0.7413 & 0.6591 \\
TabM+T & 0.7766 & 0.7085 \\
TabM+T+O & 0.7897 & 0.7362 \\
\midrule
T vs. TabM & 3.53 [0.91, 6.53] & 4.94 [0.75, 9.83] \\
O vs. T & 1.31 [$-0.50$, 3.44] & 2.77 [$-1.06$, 6.64] \\
\bottomrule
\end{tabular}
\end{table}

The cohort consists of selected historical games previously examined during development, rather than a prospectively blinded evaluation. It is small; the O gain remains uncertain. Game- and account-cluster bootstraps are separate sensitivity analyses and do not fully account for crossed dependence. Intervals condition on fitted models and the selected validation stack and do not account for model selection or multiple comparisons. These checks concern the primary action-forecasting task, not all supplementary endpoints.

\section{Confidence intervals for main-paper results}
\label{sec:main_ci}

The main paper reports point estimates for compact presentation. This section preserves the corresponding numerical confidence intervals and paired comparisons. Intervals use 2,000 bootstrap draws of complete games, condition on the fitted models and validation-selected stacks, and do not include retraining or model-selection uncertainty. Unless explicitly stated otherwise, intervals are 95\% game-bootstrap intervals and differences are in AUROC points. All compared predictors use the same resampled games in each draw. For an absolute AUROC interval we take the 2.5th and 97.5th percentiles of that model's bootstrap AUROCs; for a paired gain we take these percentiles of the within-draw AUROC differences. Overlap of separate absolute-score intervals is not a test of a between-model difference. Games are sampled with replacement and all their decisions share the multiplicity of their game. This accounts for within-game dependence, but recurring accounts can induce additional dependence across games. These are conditional evaluation intervals, not intervals over independent retraining runs. They are not adjusted for multiple comparisons. The account-disjoint analysis and its separate account-cluster sensitivity analysis are detailed in Supplementary Table~\ref{tab:account_audit}.

\subsection{Main-paper tables with confidence intervals}
\begin{table}[!ht]
\caption{Target speech and expanded discussion improve forecasting beyond TabM on both game-disjoint cohorts, including within equal-size ballots. CatBoost and RealMLP provide alternative nonlinear E0 baselines. T uses the target transcript; O adds other-player transcripts and public context. Values are AUROC [95\% game-bootstrap CI] and within-count AUROC; final rows give paired T/O gains in points with intervals for both metrics. Nonlinear E0 models and T/O use three-seed ensembles; stacks are fitted on validation. --: not reported. Full tabular and per-seed comparisons are provided in Sec.~\ref{sec:tabular_baselines}.}
\label{tab:ci_primary}
\label{tab:ci_independent_holdout}
\centering
\small
\fitwidth{
\begin{tabular}{@{}lcccc@{}}
\toprule
 & \multicolumn{2}{c}{Historical holdout} & \multicolumn{2}{c}{Game-disjoint replication} \\
\cmidrule(lr){2-3}\cmidrule(lr){4-5}
Model & AUROC [95\% CI] & Within-count & AUROC [95\% CI] & Within-count \\
\midrule
E0, logistic regression & 0.705 [0.678, 0.732] & 0.632 & 0.694 [0.678, 0.710] & 0.621 \\
\quad + T & 0.742 [0.717, 0.768] & 0.685 & 0.729 [0.713, 0.744] & 0.668 \\
\quad + T + O & 0.764 [0.740, 0.788] & 0.729 & 0.754 [0.738, 0.768] & 0.706 \\
\midrule
E0, CatBoost (boosted trees) & 0.717 [0.690, 0.742] & - & 0.707 [0.691, 0.722] & - \\
E0, RealMLP (neural network) & 0.713 [0.686, 0.739] & - & 0.703 [0.686, 0.719] & - \\
E0, TabM & 0.721 [0.695, 0.747] & 0.656 & 0.709 [0.694, 0.724] & 0.642 \\
\quad + T & 0.749 [0.724, 0.774] & 0.695 & 0.735 [0.719, 0.749] & 0.677 \\
\quad + T + O & 0.764 [0.740, 0.789] & 0.730 & 0.753 [0.738, 0.767] & 0.708 \\
\midrule
T gain over TabM (points) & +2.77 [1.74, 3.86] & +3.90 [2.08, 5.70] & +2.53 [1.75, 3.29] & +3.49 [2.34, 4.68] \\
O gain over logistic + T (points) & +2.18 [+1.22, +3.11] & +4.46 [2.82, 6.03] & +2.47 [+1.69, +3.29] & +3.83 [2.54, 5.20] \\
O gain over TabM + T (points) & +1.50 [+0.67, +2.32] & +3.47 [2.04, 4.97] & +1.83 [+1.13, +2.57] & +3.11 [1.98, 4.26] \\
\bottomrule
\end{tabular}

}
\end{table}

\begin{table}[!ht]
\caption{Capture-condition probes and paired historical forecasting comparisons. $\Delta$AUROC is the change from the reference in each block, in points with 95\% game-bootstrap intervals. The face-size probe uses cross-validated $R^2$ for log face width on 1,785 validation speeches from 705 accounts. ImageBind, Social-JEPA and the transformer pool the day's speeches. Other models use voter speech. The VLM probe uses its seed-0 decision state, and its forecasting result averages four seeds.}
\label{tab:ci_visual}
\centering
\small
\fitwidth{
\begin{tabular}{@{}lcc@{}}
\toprule
Visual representation & $\Delta$AUROC [95\% CI] & $R^2$ face size \\
\midrule
\multicolumn{3}{@{}l}{\emph{Added to linear E0: public events + ASR mentions (historical holdout)}} \\
EmotiEff face (reference) & $-$0.0 [$-$0.5, 0.4] & 0.29 \\
ImageBind video, day-pooled & $-$0.8 [$-$1.9, 0.3] & 0.68 \\
V-JEPA 2.1 clip features & 0.0 [$-$0.3, 0.4] & 0.64 \\
PE-Core clip features & +0.1 [$-$0.2, 0.4] & 0.70 \\
V-JEPA within-person change & $-$0.2 [$-$0.7, 0.3] & 0.02 \\
PE within-person change & +0.2 [$-$0.4, 0.7] & 0.05 \\
Temporal attention head, V-JEPA tokens & $-$0.3 [$-$0.7, 0.0] & 0.07 \\
Social-JEPA surprise & $-$0.1 [$-$0.8, 0.5] & 0.01 \\
\midrule
\multicolumn{3}{@{}l}{\emph{Replacing ImageBind video tokens in the text + audio + video transformer}} \\
V-JEPA dynamics tokens in the transformer & $-$0.9 [$-$1.7, $-$0.1] & 0.31 \\
\midrule
\multicolumn{3}{@{}l}{\emph{Added to the fine-tuned text VLM (four-seed ensembles)}} \\
Fine-tuned VLM, frames & +0.3 [$-$0.1, 0.7] & 0.04 \\
\bottomrule
\end{tabular}

}
\end{table}

\begin{table}[!ht]
\caption{An extra target-speech seed or a no-speech day branch does not reproduce the expanded-discussion gain. Each addition uses the same logistic E0 + three-seed T base. Values are paired $\Delta$AUROC in points [95\% CI]; these controls use logistic E0, not TabM.}
\label{tab:ci_context_controls}
\centering
\small
\fitwidth{
\begin{tabular}{@{}lc@{}}
\toprule
Addition to logistic E0 + T & $\Delta$AUROC [95\% CI] \\
\midrule
Fourth voter-only seed & $+0.05$ [$-0.06$, $+0.16$] \\
No-speech day model & $+0.06$ [$-0.12$, $+0.24$] \\
O: expanded discussion context & $+2.18$ [$+1.22$, $+3.11$] \\
\bottomrule
\end{tabular}

}
\end{table}

\begin{table}[!ht]
\centering
\caption{Target speech improves forecasting on unseen account groups by 3.53 AUROC points [0.91, 6.53]; the additional O gain remains uncertain. Frozen models are evaluated on 50 games whose account groups are absent from training and validation. Paired changes for both metrics are in points with 95\% game-bootstrap intervals, repeated from Table~\ref{tab:account_audit}.}
\label{tab:ci_unseen_accounts}
\small
\begin{tabular}{lcc}
\toprule
Model & AUROC & Within-count AUROC \\
\midrule
TabM & 0.741 & 0.659 \\
TabM+T & 0.777 & 0.708 \\
TabM+T+O & 0.790 & 0.736 \\
\midrule
T vs. TabM & +3.53 [0.91, 6.53] & +4.94 [0.75, 9.83] \\
O vs. T & +1.31 [$-0.50$, 3.44] & +2.77 [$-1.06$, 6.64] \\
\bottomrule
\end{tabular}
\end{table}
\subsection{Paired comparisons discussed in the main text}

\textbf{The target voter's speech adds information.} Adding T to TabM raises historical AUROC from 0.721 to 0.749 (+2.77 points; 95\% CI [1.74, 3.86]) and replication AUROC from 0.709 to 0.735 (+2.53 [1.75, 3.29]). Within-count AUROC rises from 0.656 to 0.695 (+3.90 points [2.08, 5.70]) and from 0.642 to 0.677 (+3.49 [2.34, 4.68]). Learned speech thus improves forecasting beyond both the public record and its shallow ASR mention features, including when comparisons hold ballot size fixed.

\textbf{Sensitivity to participant references.} In a seed-0 diagnostic, collapsing all seat references in the voter's transcript to one token [N] reduces AUROC from 0.743 to 0.684 and within-count AUROC by 9.0 points. Its stacked gain over E0 falls from +4.1 to 0.0 [$-0.3$, 0.3] points; additionally masking voting words changes AUROC by only $-0.1$. The intervention removes distinctions between mentioned participants and breaks their coreference with nominees and speakers. It supports the importance of participant-specific references in T, without identifying a reasoning mechanism or a numerical shortcut. Details and data-scaling checks are in the supplement.

The expanded discussion branch O provides complementary predictive value beyond TabM+T: AUROC reaches 0.764 on the historical holdout (+1.50 points; 95\% CI [0.67, 2.32]) and 0.753 on replication (+1.83 [1.13, 2.57]). Within-count gains are 3.47 and 3.11 points. Together, these comparisons show that the benefit occurs in two sets of games and improves ranking among decisions with ballots of the same size. Figure~\ref{fig:qualitative-examples} illustrates how the target-transcript and expanded-discussion models score two selected decisions.

Against the original logistic E0 + three-seed T base, the individual O seeds improve historical AUROC by +1.79 [0.92, 2.69], +2.28 [1.21, 3.39] and +2.00 [1.16, 2.86] points; within-count gains are 3.80, 4.47 and 4.07. These game-bootstrap intervals condition on each fitted stack.

\textbf{Factorized context and unseen accounts.} 
In the matched O-branch audit, adding other-player speech with prior-day history present improves AUROC by 0.85 points on the historical holdout (95\% CI [$-0.11$, 1.82]) and by 1.38 points on game-disjoint replication ([0.73, 2.07]). The replication interval excludes zero, whereas the historical interval does not. E0 retains public history and shallow ASR features in both comparisons. Separately, frozen-model evaluation on 50 account-disjoint games retains a 3.53-point gain from T over TabM ([0.91, 6.53]); the additional O gain of 1.31 points ([$-0.50$, 3.44]) remains uncertain. These games were selected from previously examined historical data. Full protocols and intervals are reported in Sec.~\ref{sec:factor_account_audit} (Tables~\ref{tab:factor_account_audit}--\ref{tab:account_audit}).

The complete TabM and logistic stacks differ by only +0.01 [$-0.32$, 0.32] points on the historical holdout and $-0.07$ [$-0.25$, 0.08] on replication. TabM establishes a stronger starting baseline; its final stack does not establish a further AUROC improvement. Per-seed controls and the matched-validation-size comparison are in the supplement.

\section{Additional result files}
\label{sec:artifacts}

Published code, result summaries and the embedding release are inventoried in Sec.~\ref{sec:release}.

\ifdefined\COMBINEDSUPP
\else
\clearpage
{\small\bibliographystyle{ieeenat_fullname}\bibliography{main}}
\end{document}
\fi

\fi
\end{document}